\documentclass[]{TEAI}

\usepackage{array}
\headerlogos{%
  \headerlogo{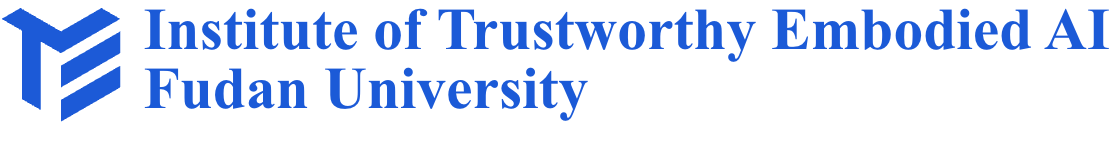}\hfill
  \headerlogo[trim=0 132 4 124,clip]{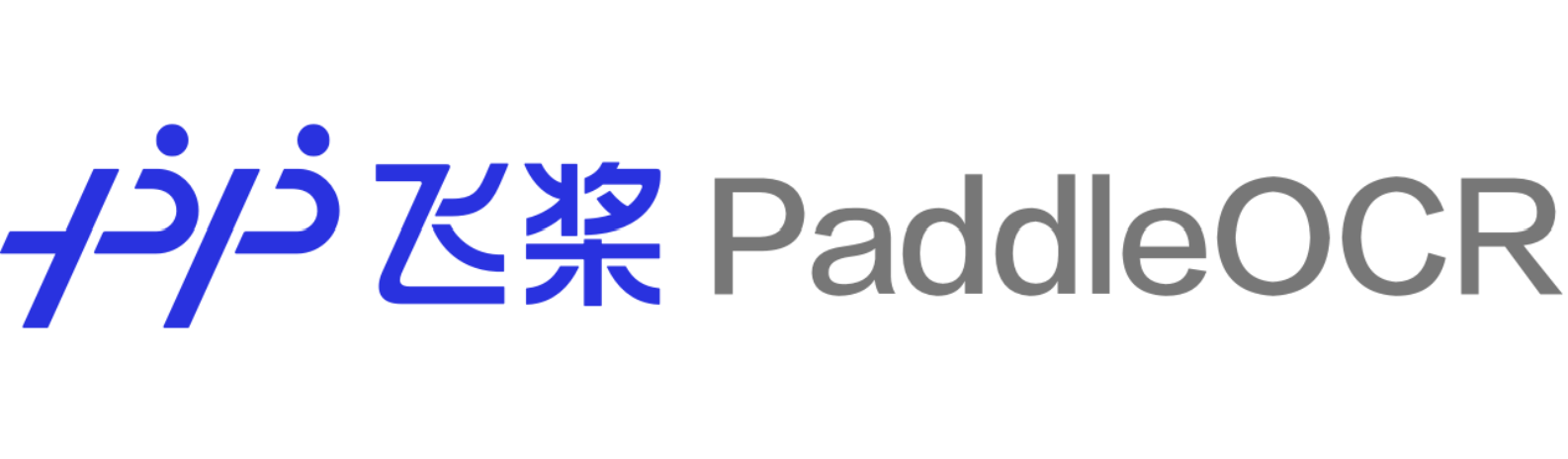}%
}

\title{D\textsuperscript{2}RO: Local--Global Dual-Relation Reading Order Prediction in End-to-End Document Layout Analysis}

\author{
    Jiyu Zhuang\textsuperscript{1,$*$},
    Yongkun Du\textsuperscript{1,$*$},
    Cheng Cui\textsuperscript{2},
    Tingquan Gao\textsuperscript{2},
    Changda Zhou\textsuperscript{2}, \\
    Xueqing Wang\textsuperscript{2},
    Ting Sun\textsuperscript{2},
    Yi Liu\textsuperscript{2},
    Pinxuan Chen\textsuperscript{1},
    Zhixian Li\textsuperscript{1},
    Zhineng Chen\textsuperscript{1,$\dagger$}
}

\affiliation[1]{\mbox{Institute of Trustworthy Embodied AI, Fudan University}}
\affiliation[2]{\mbox{Baidu Inc.}}

\abstract{
End-to-end document layout analysis jointly performs element localization and reading-order prediction (ROP) within a single forward pass and has attracted attention for its simplicity and efficiency. ROP, as a critical subtask, arranges layout elements into an intended sequence with human reading conventions. Existing methods model it in a single flat manner---as one global permutation, or as a single global relative relation over all element pairs---collapsing order evidence of different scopes onto one plane. However, reading order is not a single flat relation but a structured one spanning different scopes and semantic levels. We therefore rethink reading-order formulation in end-to-end layout analysis and characterize it hierarchically with two relations---a local direct-successor and a global relative relation---capturing local step-by-step continuity and global overall ordering, and thread this local--global dual-relation principle through task formulation, model architecture, and decoding. Building on this, we propose \textbf{D\textsuperscript{2}RO}, a hierarchical dual-relation framework on a purely visual, query-based analyzer: it jointly predicts both relations from shared element queries and coordinates local paths with global order via a Successor-to-Relative (S2R) module, while a four-point box supports relation reasoning under real-world distortions. Across one original and five real-world scenarios, three difficulty levels, and four recognition backends, D\textsuperscript{2}RO consistently attains the lowest reading-order Edit Distance, with its advantage widening as complexity grows---the Edit Distance reduction over the prior best method rising from 18.99\% on Easy to 41.38\% on Hard; it also adapts to diverse recognition models and improves their parsing performance.
}

\correspondence{\email{zhinchen@fudan.edu.cn}}

\begin{document}
\maketitle
\renewcommand{\thefootnote}{}
\footnotetext{$^*$Equal contribution. \quad $^\dagger$Corresponding author.}
\renewcommand{\thefootnote}{\arabic{footnote}}

\section{Introduction}

\begin{figure*}[tp]
\centering
\includegraphics[width=\textwidth]{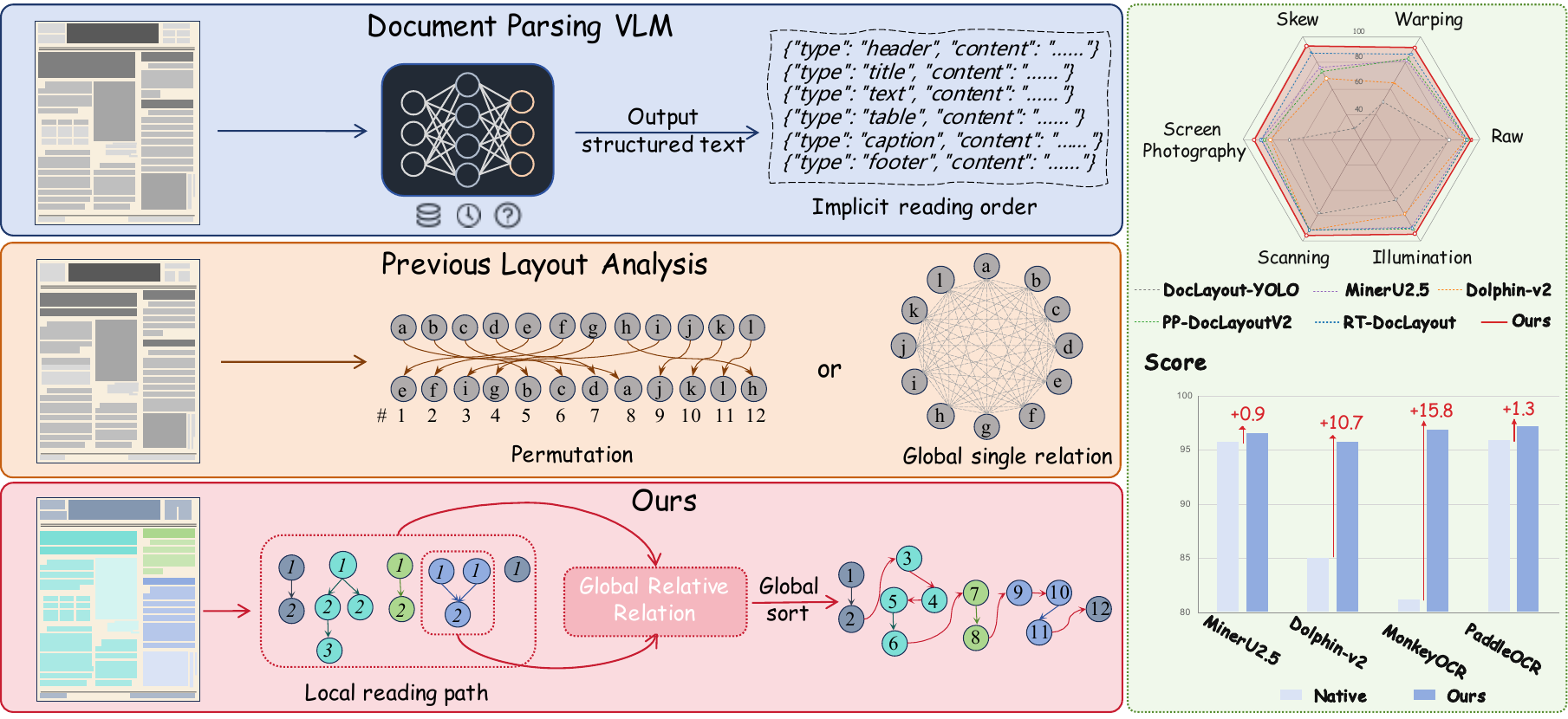}
\caption{Reading-order paradigms and results. \emph{Left:} document-parsing VLMs implicitly encode reading order in a generated element sequence; previous layout analyzers either output a single permutation or place all element pairs on one relation plane judged by a single global relative relation; D\textsuperscript{2}RO builds local reading paths through direct successors and uses a global relative relation to resolve within-path ambiguities and order the paths. \emph{Right:} both plots report the reading-order score Score $=100\times(1-\text{Edit Distance})$ (higher is better). The radar (top) fixes PaddleOCR-VL-1.5 as the recognition model and compares layout analysis models across six scenarios (OmniDocBench v1.5 and Real5-OmniDocBench); the bars (bottom) report D\textsuperscript{2}RO's reading-order improvement over each system's native layout module across recognition models on OmniDocBench v1.5.}
\label{fig:teaser}
\end{figure*}

As a key structural front end for intelligent document parsing, document layout analysis (DLA) converts document images into a structured sequence of layout elements, within which reading-order prediction (ROP) organizes these elements in an order consistent with human reading habits. While element detection \citep{zhao2024doclayoutyolo,li2022dit} and recognition \citep{du2026unirec,zhang2026ppocrv6,du2022svtr} are increasingly mature, ROP remains an insufficiently solved and long-overlooked difficulty, yet one of major importance to document parsing quality: a correct reading order determines the semantic coherence of the parsed content, and seemingly minor ordering deviations can substantially affect downstream tasks such as information extraction, document question answering, and reasoning, and even the human reading experience. Although existing methods have achieved certain progress, real-world challenges---multi-column layouts, nested structures, and layout diversity---still challenge the stability of ROP.

Existing work on recovering complete reading order from raw images exhibits three typical system paradigms (Figure~\ref{fig:teaser}, left). First, document-parsing VLMs, at the layout-analysis stage, implicitly encode reading order in the generated sequence of layout elements. Although they achieve strong parsing performance, they commonly rely on large-scale training data and large parameter counts, resulting in high inference costs \citep{niu2025mineru25,feng2025dolphin,li2025monkeyocr}. Conventional two-stage DLA models first detect layout elements and then predict reading order separately, allowing localization errors from the first stage to propagate into the second and cause cascading errors \citep{ppdoclayoutv2}. More recently, end-to-end models such as DLAFormer and RT-DocLayout jointly localize elements and predict reading order in a unified framework, reducing stage separation and error propagation \citep{wang2024dlaformer,cui2026rtdoclayout}. However, existing methods often produce disordered reading-order predictions on complex layouts, which we find mainly stems from a task formulation that cannot fully express the information required to reconstruct reading order.

As illustrated in Figure~\ref{fig:teaser} (left, middle), existing DLA methods typically model reading order in a single, flat manner. One line of work models reading order as a single permutation of layout elements, assigning each element a global rank; this directly matches the complete sequence required downstream, but forces a complex page---one readable in multiple reasonable ways---into a single linear sequence \citep{zhang2024modeling}. Another line predicts a uniform global relative relation for arbitrary element pairs and recovers the sequence accordingly; this provides order evidence across arbitrary ranges, yet judges all pairs on a single relational plane and lets evidence of different scopes be carried by one relation. In a multi-section newspaper, a reader proceeds within an article from its heading through consecutive paragraphs and captions, and only after finishing the current content uses the overall layout to move to another section: the former depends on a few critical one-step transitions, the latter on overall precedence across content paths. A single relation modeling both levels alike cannot distinguish continuity within a section from ordering between sections, and numerous cross-region pairs may interfere with essential local transitions, making the reading flow jump away before the current content is finished. Neither a single permutation nor a single flat relation, therefore, explicitly preserves the order evidence of different scopes required to reconstruct reading order.

These two kinds of order evidence of different scopes are exactly what the human reading process---advancing through local content and then organizing the whole page globally---relies on, and are indispensable for reconstructing the complete reading order. Inspired by this, we rethink ROP for end-to-end DLA and propose \textbf{D\textsuperscript{2}RO} (Dual-Relation Reading Order), a hierarchical local--global dual-relation framework (Figure~\ref{fig:teaser}, left, bottom). At the task level, a \emph{direct-successor relation} models local one-step transitions in the reading topology and answers ``which element should be read next?'', while a \emph{global relative relation} models page-level order across arbitrary ranges and supplies evidence when local links are missing or ambiguous, or when different paths must be ordered. D\textsuperscript{2}RO uses shared quadrilateral query representations to jointly predict the two relations and a Successor-to-Relative (S2R) mechanism to turn the multi-step precedence implied by successor paths into global-order evidence, coordinating the local and global relations. In decoding, successor relations form local paths as the backbone, while the global relative relation resolves local ambiguities and orders different paths. This hierarchical local--global dual-relation principle thus unifies task formulation, model architecture, and structural decoding; without extra section-boundary annotations, D\textsuperscript{2}RO models reading order at both the local and global levels while producing a complete linear sequence.

Our contributions are threefold:
\begin{itemize}
    \item We rethink the formulation of ROP for end-to-end DLA, using local direct-successor and global relative relations to hierarchically model one-step content transitions and the global page-level view of reading order. We carry this hierarchical local--global dual-relation principle consistently through task formulation, model architecture, and structural decoding.
    \item We propose D\textsuperscript{2}RO, which, for end-to-end DLA, jointly predicts both reading-order relations from shared element queries, coordinates and unifies local paths and global order through S2R, and recovers a complete sequence through hierarchical structural decoding with local paths as the backbone and global relative relations as complementary evidence; quadrilateral boxes further support element representation on geometrically irregular pages.
    \item Across one original and five real-world challenge scenarios at three difficulty levels and with different recognition backends, D\textsuperscript{2}RO achieves state-of-the-art performance among the compared DLA models while maintaining robustness and generalizability; its advantage grows as ROP becomes more difficult.
\end{itemize}

\begin{figure*}[t!]
\centering
\includegraphics[width=\textwidth]{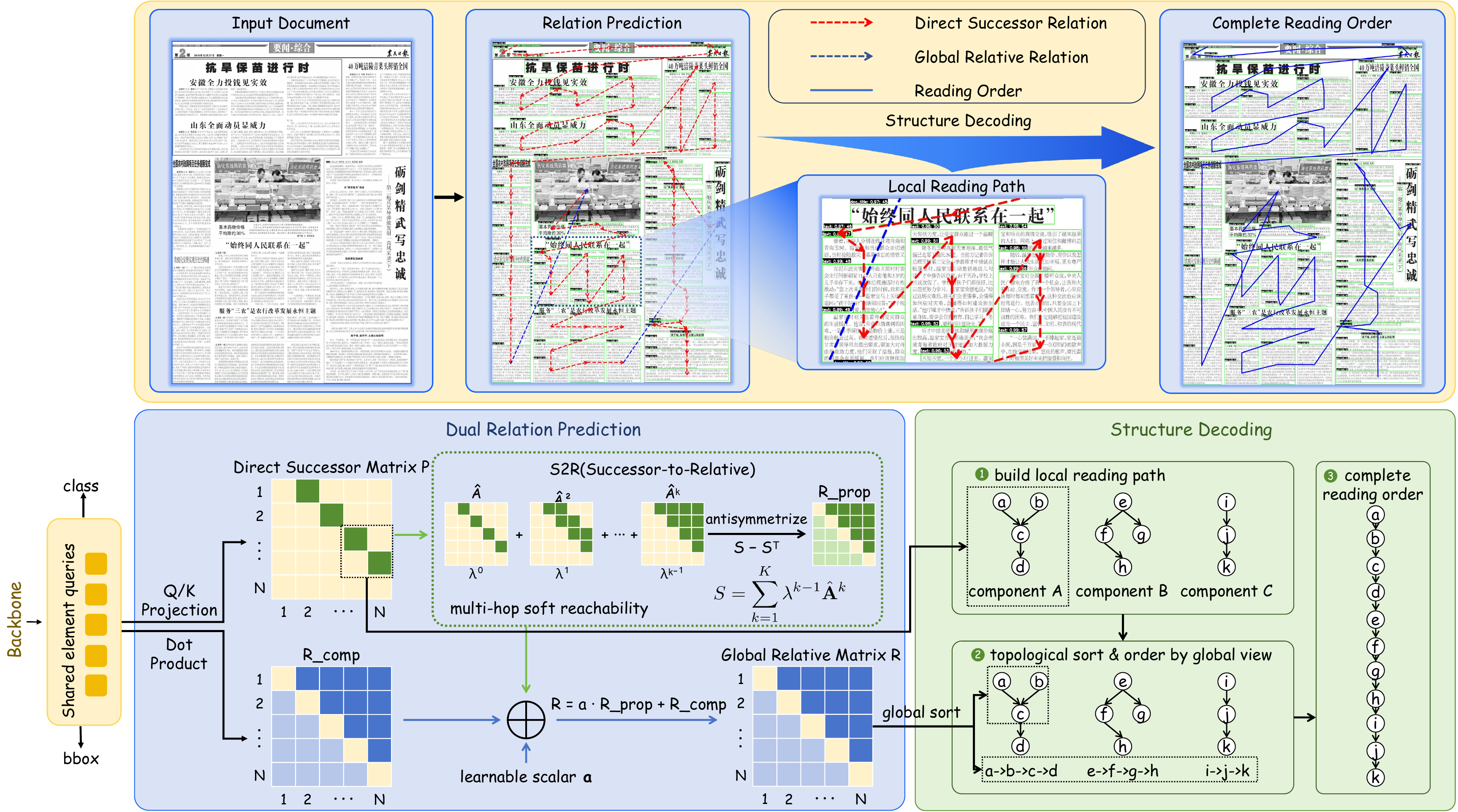}
\caption{Overview of D\textsuperscript{2}RO. Top: the evolution of a real page through the forward pass. Bottom: the pipeline that jointly predicts the local and global reading-order relations from shared element queries, coordinates them with S2R, and recovers the complete reading order via structural decoding.}
\label{fig:architecture}
\end{figure*}

\section{Related Work}

\subsection{Reading Order Prediction}

ROP arranges given page elements into a sequence consistent with human reading. Classical methods rely on geometric rules such as XY-cut \citep{ha1995xycut} and are brittle on complex layouts, while learning-based methods predict the order from element features: LayoutReader formulates it as sequence generation over OCR units \citep{wang2021layoutreader}, Liang et al. predict pairwise reading relations from multimodal features \citep{liang2024multimodalro}, and Zhang et al. introduce a direct-successor relation between element pairs \citep{zhang2024modeling}. These methods run as a separate stage after detection, so upstream detection errors propagate into the predicted order.

\subsection{Document Layout Analysis}

DLA converts a document image into a structured sequence of layout elements, with large benchmarks such as PubLayNet and DocLayNet driving its progress \citep{zhong2019publaynet,pfizmann2022doclaynet}. Early approaches model layout structure and reading order through graphs and multimodal relations \citep{prasad2019conjugategraph,zhang2021vsr,chen2025graphdoc}. PP-DocLayoutV2 first detects the layout and then orders the elements with a dedicated stage \citep{ppdoclayoutv2}. More recent models instead build on query-based detection \citep{carion2020detr} to couple detection and ordering: DLAFormer casts elements, logical roles, and reading-order relations as a unified relation-prediction problem over Transformer queries \citep{wang2024dlaformer}, and RT-DocLayout predicts elements and global pairwise order from shared queries \citep{cui2026rtdoclayout}. By coupling detection and ordering, these models mitigate error propagation, but still express reading order as a single permutation or a single global relation, without separating local step-by-step continuity from the global overall order.

\subsection{Document Parsing}

Document parsing models convert a page image directly into structured, reading-ordered content, building on multimodal document understanding pretraining \citep{xu2021layoutlmv2,huang2022layoutlmv3,hu2024mplugdocowl15}. Some adopt a two-stage paradigm \citep{niu2025mineru25,feng2025dolphin,li2025monkeyocr}, generating a reading-ordered element sequence before a recognition stage; others \citep{wei2025deepseekocr,hunyuan2025ocr} generate the content end-to-end. In either case, reading order emerges implicitly from the generated sequence rather than as an explicit relation that can be supervised or reused.

\section{Method}

\subsection{Architecture Overview}

D\textsuperscript{2}RO is a purely visual, query-based end-to-end layout analyzer built on RT-DETR~\citep{zhao2024rtdetr} (Figure~\ref{fig:architecture}). A visual backbone and encoder map a document image into shared element queries, each predicting an element category, a quadrilateral box, and reading-order relations, so localization and reading-order reasoning share one representation. On top of these queries, two relation heads output a local direct-successor relation for one-step transitions and a global relative relation for arbitrary-distance precedence; a Successor-to-Relative (S2R) module keeps the two consistent, and a structural decoder builds local paths from successors and arranges them with the global relation into the complete sequence. The whole model runs in a single forward pass and decodes deterministically.

\subsection{Reading Order Prediction}

\subsubsection{Hierarchical Local--Global Dual-Relation Modeling}

Although ROP must output a complete sequence, the task need not be modeled as a fixed sequence or a single relation---both collapse order evidence of different scopes onto one plane and obscure the task's relational structure. Reading order in fact spans two scopes that no single representation can carry at once: local one-step continuity and global overall ordering. D\textsuperscript{2}RO therefore models it with two relations: a local direct-successor relation for one-step transitions between adjacent elements and a global relative relation for the overall order at arbitrary distances. Let $o_i$ be the annotated reading rank of $v_i$ among the $N$ valid layout elements output by the model.

The global relative relation score matrix $R_{\mathrm{comp}}\in\mathbb{R}^{N\times N}$ is defined as
\begin{equation}
R_{\mathrm{comp},ij}>0 \Leftrightarrow o_i<o_j, \qquad
R_{\mathrm{comp},ij}=-R_{\mathrm{comp},ji}.
\end{equation}
That is, $R_{\mathrm{comp},ij}>0$ exactly when $v_i$ precedes $v_j$ in reading rank, and the matrix is antisymmetric. The direct-successor score matrix $P\in\mathbb{R}^{N\times N}$ is defined as
\begin{equation}
P_{ij}>0 \Leftrightarrow o_j=o_i+1.
\end{equation}
That is, $P_{ij}>0$ exactly when $v_j$ immediately follows $v_i$ in the reading topology.

Both relations are derived from the same absolute ranks $o_i$ and need no extra annotation: the local--global hierarchy is one of \emph{modeling}, not of the task or its ground truth. They do not split the ground truth but extract two complementary relational views from the same unique order---$P$ for one-step adjacency, $R_{\mathrm{comp}}$ for arbitrary-distance precedence.

D\textsuperscript{2}RO predicts both relations from shared element queries. For retained query representations $\mathbf{h}_i$ and $\mathbf{h}_j$, two independently parameterized bilinear heads compute the pairwise relations:
\begin{equation}
R_{\mathrm{comp},ij}=f_{\mathrm{rel}}(\mathbf{h}_i,\mathbf{h}_j),\qquad
P_{ij}=f_{\mathrm{succ}}(\mathbf{h}_i,\mathbf{h}_j).
\end{equation}
The global head subtracts bidirectional scores to enforce this antisymmetry by construction, while the successor head keeps a general directed form with its diagonal masked. The two heads share query features but not relation parameters, so the global head learns arbitrary-span precedence comparison while the successor head concentrates on one-step continuity.

\subsubsection{Successor-to-Relative Coordination}

The precedence established by the local path should be reflected in the global order; if the two heads learn independently, they may drift apart or even conflict. S2R (Successor-to-Relative) closes this gap---structurally propagating the multi-step precedence implied by the local path into global evidence, so the global relation focuses on the long-range order that local continuity cannot cover, letting the local and global relations jointly express one reading order.

We first transform successor scores into a soft adjacency matrix without self-loops:
\begin{equation}
A=\operatorname{stopgrad}\left(\sigma(P)\odot(\mathbf{1}-\mathbf{I})\right),
\end{equation}
where $\sigma$ is the sigmoid function and $\mathbf{I}$ is the identity matrix. To limit the accumulation of high-outdegree nodes and noisy edges during multi-hop propagation, S2R normalizes each row:
\begin{equation}
\hat{A}_{ij}=\frac{A_{ij}}{\max\left(1,\sum_j A_{ij}\right)}.
\end{equation}
It then accumulates decayed reachability up to $K$ hops, aggregating the multi-step precedence of the local path into a soft transitive closure:
\begin{equation}
S=\sum_{k=1}^{K}\lambda^{k-1}\hat{A}^{k},
\end{equation}
where $\lambda$ controls long-path decay; this finite-step power sum is a soft approximation of the multi-step precedence rather than an exact Boolean reachability. Subtracting reachability in opposite directions yields an antisymmetric propagated relation:
\begin{equation}
R_{\mathrm{prop}}=S-S^{\mathsf{T}}.
\end{equation}
So $R_{\mathrm{prop},ij}>0$ when $v_i$ is more likely to reach $v_j$ than the reverse, giving the part of the global precedence determined by local successor structure. S2R adds it to the directly predicted global relation through a gated residual:
\begin{equation}
R=aR_{\mathrm{prop}}+R_{\mathrm{comp}},
\label{eq:s2r}
\end{equation}
where $a$ is a learnable scalar initialized to zero, so training starts from $R=R_{\mathrm{comp}}$; as the successor relation becomes reliable, $a$ grows to absorb the locally determinable global evidence.

\subsubsection{Local--Global Structural Decoding}

At inference the two relations retain their division of labor to recover the complete permutation $\pi$. We keep high-confidence successor edges with $\sigma(P_{ij})>0.5$ to build a directed successor graph, removing the lowest-confidence edge on any cycle until it is topologically sortable; the graph naturally forms one or more weakly connected components. Within each component, Kahn's topological sort is driven by the in-degree of successor edges; only when several zero-indegree candidates appear at the same step and the successor graph cannot uniquely determine the next element does the decoder compare those candidates pairwise by the global relative relation $R$ and emit the one it ranks earliest. Components are ordered by the same relation: each element's global precedence vote is the column-wise sum $\sum_i\sigma(R_{ij})$---its expected number of predecessors---and components are sorted in ascending order of the mean vote over their elements. Concatenating the intra-component sequences in this order yields $\pi$ over all valid elements.

\subsection{Quadrilateral Geometry Enhancement}

Reliable relation reasoning depends on reliable element representations. On skewed, warped, and other complex pages, axis-aligned boxes include much irrelevant background and fail to fit true element boundaries, introducing noise into the element's visual representation. To represent such regions accurately, D\textsuperscript{2}RO parameterizes each quadrilateral with a ten-dimensional center--corner offset $\mathbf{b}^{q}=[c_x,c_y,\Delta x_1,\Delta y_1,\ldots,\Delta x_4,\Delta y_4]$, where $(c_x,c_y)$ is the region center and the four offsets define its corners $\mathbf{p}_k$. To learn geometrically robust four-point localization, we design a random perspective augmentation: a perspective transform is applied directly to the four corners of each element to simulate real skew and warping. To train the quadrilateral end-to-end while avoiding non-differentiable polygon clipping, the matching cost, geometric loss, and quality target all adopt a differentiable Gaussian-overlap approximation~\citep{llerena2021probiou}: each quad is cast as a 2D Gaussian whose corner scatter forms the covariance,
\begin{equation}
\begin{aligned}
g(\mathbf{b}^{q})&=\mathcal{N}(\boldsymbol{\mu},\Sigma),\quad
\boldsymbol{\mu}=(c_x,c_y),\\
\Sigma&=\tfrac{1}{4}\sum_{k=1}^{4}(\mathbf{p}_k-\boldsymbol{\mu})(\mathbf{p}_k-\boldsymbol{\mu})^{\!\top},
\end{aligned}
\end{equation}
and two quads' overlap is scored by $\mathrm{IoU}^{g}_{ij}=1-\sqrt{1-e^{-B_{ij}}}$, where $B_{ij}$ is the Bhattacharyya distance between their Gaussians.

\subsection{Losses and Joint Optimization}

Hungarian matching first establishes a one-to-one correspondence between predicted queries and annotated elements using classification, quadrilateral-coordinate, and geometric-overlap costs, and matched pairs then define the two relation targets:
\begin{equation}
Y^{\mathrm{rel}}_{ij}=\mathbb{I}[o_i<o_j],\qquad
Y^{\mathrm{succ}}_{ij}=\mathbb{I}[o_j=o_i+1].
\end{equation}

The detection loss combines classification, quadrilateral-coordinate regression, and geometric-overlap terms:
\begin{equation}
\mathcal{L}_{\mathrm{det}}=
\lambda_{\mathrm{cls}}\mathcal{L}_{\mathrm{cls}}+
\lambda_{\mathrm{coord}}\mathcal{L}_{\mathrm{coord}}+
\lambda_{\mathrm{geo}}\mathcal{L}_{\mathrm{geo}}.
\end{equation}
The global-relation loss applies to the S2R-fused matrix $R$ over the set $\Omega$ of valid matched pairs:
\begin{equation}
\mathcal{L}_{\mathrm{rel}}=
\frac{1}{|\Omega|}\sum_{(i,j)\in\Omega}
w_{ij}\,\ell_{\mathrm{GCE}}(\sigma(R_{ij}),Y^{\mathrm{rel}}_{ij}),
\end{equation}
where $w_{ij}$ balances relation samples. Because positive successor edges are sparse, the successor loss is a per-row multi-label cross-entropy over each element's candidate successors:
\begin{equation}
\mathcal{L}_{\mathrm{succ}}=
\frac{1}{N}\sum_{i=1}^{N}
\ell_{\mathrm{MLCE}}(P_{i,:},Y^{\mathrm{succ}}_{i,:}).
\end{equation}
The final objective jointly optimizes detection and both relations:
\begin{equation}
\mathcal{L}=\mathcal{L}_{\mathrm{det}}+
\lambda_{\mathrm{rel}}\mathcal{L}_{\mathrm{rel}}+
\lambda_{\mathrm{succ}}\mathcal{L}_{\mathrm{succ}}.
\end{equation}
The same supervision is applied to the intermediate decoder layers.

\section{Experiments}

\begin{table}[t]
\centering
\begin{tabular}{l r r r r}
\toprule
Difficulty & \emph{ro\_count} & Pages & Share & Mean \\
\midrule
Easy & 1--10 & 664 & 49.0\% & 5.2 \\
Middle & 11--20 & 394 & 29.1\% & 14.6 \\
Hard & $>20$ & 297 & 21.9\% & 46.4 \\
\midrule
Total & -- & 1,355 & 100\% & -- \\
\bottomrule
\end{tabular}
\caption{Difficulty partition on OmniDocBench v1.5 by the number of elements evaluated for reading order.}
\label{tab:difficulty-split}
\end{table}
\begin{table}[t]
\centering
{\small\renewcommand{\arraystretch}{0.88}
\setlength{\tabcolsep}{1mm}
\begin{tabular*}{\linewidth}{@{\extracolsep{\fill}} c l c c c c c c @{}}
\toprule
Difficulty & Model & Raw & Illum. & Scan & Screen & Skew & Warp \\
\midrule
\multirow{6}{*}{All} & DocLayout-YOLO & 0.169 & 0.228 & 0.180 & 0.261 & 0.583 & 0.349 \\
 & MinerU2.5 & 0.051 & 0.059 & 0.054 & 0.052 & 0.131 & 0.093 \\
 & Dolphin-v2 & 0.060 & 0.123 & 0.062 & 0.087 & 0.175 & 0.196 \\
 & PP-DocLayoutV2 & 0.042 & 0.056 & 0.048 & 0.107 & 0.183 & 0.097 \\
 & RT-DocLayout & 0.042 & 0.052 & 0.045 & 0.060 & 0.062 & 0.063 \\
 & \textbf{D\textsuperscript{2}RO} & \textbf{0.029} & \textbf{0.039} & \textbf{0.031} & \textbf{0.044} & \textbf{0.037} & \textbf{0.043} \\
\midrule
\multirow{6}{*}{Easy} & DocLayout-YOLO & 0.179 & 0.209 & 0.184 & 0.252 & 0.553 & 0.299 \\
 & MinerU2.5 & 0.034 & 0.038 & 0.040 & 0.031 & 0.072 & 0.052 \\
 & Dolphin-v2 & 0.048 & 0.072 & 0.051 & 0.048 & 0.104 & 0.105 \\
 & PP-DocLayoutV2 & 0.021 & 0.030 & 0.027 & 0.080 & 0.148 & 0.058 \\
 & RT-DocLayout & 0.022 & 0.026 & 0.022 & 0.035 & 0.033 & 0.032 \\
 & \textbf{D\textsuperscript{2}RO} & \textbf{0.017} & \textbf{0.025} & \textbf{0.017} & \textbf{0.030} & \textbf{0.021} & \textbf{0.028} \\
\midrule
\multirow{6}{*}{Middle} & DocLayout-YOLO & 0.127 & 0.181 & 0.140 & 0.233 & 0.535 & 0.308 \\
 & MinerU2.5 & 0.047 & 0.048 & 0.046 & \textbf{0.034} & 0.142 & 0.090 \\
 & Dolphin-v2 & 0.051 & 0.130 & 0.057 & 0.076 & 0.173 & 0.214 \\
 & PP-DocLayoutV2 & 0.046 & 0.061 & 0.047 & 0.123 & 0.173 & 0.106 \\
 & RT-DocLayout & 0.039 & 0.050 & 0.046 & 0.052 & 0.063 & 0.062 \\
 & \textbf{D\textsuperscript{2}RO} & \textbf{0.030} & \textbf{0.042} & \textbf{0.034} & 0.042 & \textbf{0.041} & \textbf{0.044} \\
\midrule
\multirow{6}{*}{Hard} & DocLayout-YOLO & 0.204 & 0.331 & 0.224 & 0.314 & 0.709 & 0.503 \\
 & MinerU2.5 & 0.092 & 0.115 & 0.091 & 0.120 & 0.235 & 0.180 \\
 & Dolphin-v2 & 0.096 & 0.217 & 0.093 & 0.181 & 0.323 & 0.357 \\
 & PP-DocLayoutV2 & 0.081 & 0.101 & 0.092 & 0.143 & 0.265 & 0.164 \\
 & RT-DocLayout & 0.088 & 0.106 & 0.091 & 0.119 & 0.120 & 0.127 \\
 & \textbf{D\textsuperscript{2}RO} & \textbf{0.051} & \textbf{0.064} & \textbf{0.054} & \textbf{0.075} & \textbf{0.063} & \textbf{0.075} \\
\bottomrule
\end{tabular*}
}
\caption{Reading-order Edit Distance ($\downarrow$) by page difficulty.}
\label{tab:difficulty}
\end{table}

\subsection{Datasets and Implementation Details}

We train D\textsuperscript{2}RO on a large-scale corpus of roughly 38k manually annotated pages spanning diverse domains---academic papers, textbooks, reports, newspapers, and receipts---where every page carries element-level boundaries over 25 layout categories together with an absolute reading-order annotation. For evaluation we adopt OmniDocBench~\citep{ouyang2024omnidocbench} and its physically reconstructed counterpart Real5-OmniDocBench~\citep{cui2026real5}. The 1,355 digital pages of OmniDocBench~v1.5 form the \emph{Raw} scenario, while Real5-OmniDocBench reconstructs the same pages one-to-one across five real-world scenarios---Scanning, Skew, Warping, Screen-Photography, and Illumination. We report the official normalized Edit Distance for reading order (lower is better) and the official Overall score for end-to-end parsing quality (higher is better).

\begin{table*}[t]
\centering
{\footnotesize\renewcommand{\arraystretch}{0.88}
\setlength{\tabcolsep}{1.2mm}
\begin{tabular*}{\textwidth}{@{\extracolsep{\fill}} c c c c c c c c c c @{}}
\toprule
Layout Analysis & Params & Recognition Method & Raw & Illum. & Scan & Screen & Skew & Warp & Avg \\
\midrule
\multirow{4}{*}{DocLayout-YOLO} & \multirow{4}{*}{20M} & MonkeyOCR & 0.169 & 0.230 & 0.179 & 0.264 & 0.579 & 0.342 & 0.294 \\
 & & MinerU2.5 & 0.177 & 0.237 & 0.182 & 0.272 & 0.603 & 0.364 & 0.306 \\
 & & Dolphin-v2 & 0.178 & 0.241 & 0.186 & 0.268 & 0.587 & 0.358 & 0.303 \\
 & & PaddleOCR-VL-1.5 & 0.169 & 0.228 & 0.180 & 0.261 & 0.583 & 0.349 & 0.295 \\
\midrule
\multirow{4}{*}{Dolphin-v2} & \multirow{4}{*}{3B} & MonkeyOCR & 0.061 & 0.128 & 0.063 & 0.091 & 0.184 & 0.184 & 0.119 \\
 & & MinerU2.5 & 0.067 & 0.252 & 0.074 & 0.130 & 0.405 & 0.356 & 0.214 \\
 & & Dolphin-v2 & 0.067 & 0.192 & 0.076 & 0.138 & 0.250 & 0.246 & 0.162 \\
 & & PaddleOCR-VL-1.5 & 0.060 & 0.123 & 0.062 & 0.087 & 0.175 & 0.196 & 0.117 \\
\midrule
\multirow{4}{*}{MinerU2.5} & \multirow{4}{*}{1.2B} & MonkeyOCR & 0.050 & 0.065 & 0.056 & 0.061 & 0.123 & 0.089 & 0.074 \\
 & & MinerU2.5 & 0.053 & 0.072 & 0.066 & 0.066 & 0.171 & 0.115 & 0.091 \\
 & & Dolphin-v2 & 0.062 & 0.077 & 0.066 & 0.071 & 0.225 & 0.097 & 0.100 \\
 & & PaddleOCR-VL-1.5 & 0.051 & 0.058 & 0.054 & 0.052 & 0.131 & 0.093 & 0.073 \\
\midrule
\multirow{4}{*}{PP-DocLayoutV2} & \multirow{4}{*}{53M} & MonkeyOCR & 0.045 & 0.060 & 0.052 & 0.113 & 0.177 & 0.091 & 0.090 \\
 & & MinerU2.5 & 0.051 & 0.069 & 0.055 & 0.122 & 0.230 & 0.116 & 0.107 \\
 & & Dolphin-v2 & 0.067 & 0.073 & 0.062 & 0.126 & 0.188 & 0.101 & 0.103 \\
 & & PaddleOCR-VL-1.5 & 0.042 & 0.056 & 0.048 & 0.107 & 0.183 & 0.097 & 0.089 \\
\midrule
\multirow{4}{*}{RT-DocLayout} & \multirow{4}{*}{33M} & MonkeyOCR & 0.044 & 0.058 & 0.046 & 0.063 & 0.066 & 0.069 & 0.058 \\
 & & MinerU2.5 & 0.049 & 0.066 & 0.049 & 0.070 & 0.070 & 0.075 & 0.063 \\
 & & Dolphin-v2 & 0.058 & 0.070 & 0.059 & 0.079 & 0.078 & 0.078 & 0.070 \\
 & & PaddleOCR-VL-1.5 & 0.042 & 0.052 & 0.046 & 0.059 & 0.062 & 0.063 & 0.054 \\
\midrule
\multirow{4}{*}{\textbf{D\textsuperscript{2}RO}} & \multirow{4}{*}{33M} & MonkeyOCR & \textbf{0.031} & \textbf{0.043} & \textbf{0.033} & \textbf{0.051} & \textbf{0.041} & \textbf{0.046} & \textbf{0.041} \\
 & & MinerU2.5 & \textbf{0.035} & \textbf{0.052} & \textbf{0.038} & \textbf{0.058} & \textbf{0.047} & \textbf{0.058} & \textbf{0.048} \\
 & & Dolphin-v2 & \textbf{0.043} & \textbf{0.056} & \textbf{0.045} & \textbf{0.067} & \textbf{0.051} & \textbf{0.053} & \textbf{0.053} \\
 & & PaddleOCR-VL-1.5 & \textbf{0.029} & \textbf{0.039} & \textbf{0.031} & \textbf{0.044} & \textbf{0.037} & \textbf{0.043} & \textbf{0.037} \\
\bottomrule
\end{tabular*}
}
\caption{Reading-order Edit Distance ($\downarrow$) of different layout-analysis frontends paired with four recognition backends, across the original scenario (Raw) and five real-world challenges. Avg is the six-scenario mean. Best per backend and scenario in bold.}
\label{tab:backends}
\end{table*}

D\textsuperscript{2}RO is initialized from the pretrained weights of PP-DocLayout\_plus-L. We train it for 200 epochs with AdamW (base learning rate $4\times10^{-4}$, weight decay $10^{-4}$, gradient clipping $0.1$) at batch size 8, using linear warmup and EMA (decay 0.9999). The objective jointly optimizes detection and both relations, weighting the classification, box, and geometric-overlap losses by $1$/$5$/$2$ and the global-relation and successor terms by $10$/$3$; S2R accumulates $K{=}3$ hops with decay $\lambda{=}0.5$. For a controlled comparison, RT-DocLayout is retrained on the same corpus, initialization, and schedule as D\textsuperscript{2}RO; other analyzers use official weights under an identical recognition backend and evaluation protocol. All models are trained on eight NVIDIA A800-80GB GPUs; code will be released upon publication.

\subsection{Reading Order across Difficulty Levels}

We first use PaddleOCR-VL-1.5 as the recognition model, vary only the DLA frontend, and examine how reading order scales with page complexity. Using the number of elements evaluated for reading order (\emph{ro\_count}) as a difficulty indicator, we split the pages into Easy, Middle, and Hard subsets; Table~\ref{tab:difficulty-split} gives the thresholds and statistics. Table~\ref{tab:difficulty} reports normalized reading-order Edit Distance across the six scenarios over all pages (All) and the three difficulty levels. D\textsuperscript{2}RO attains the lowest six-scenario average at every difficulty level and is best in every scenario except Screen-Photography under Middle. Against RT-DocLayout, the six-scenario average drops from 0.028/0.052/0.108 to 0.023/0.039/0.064 on Easy/Middle/Hard, with the relative reduction widening from 18.99\% to 25.34\% to 41.38\%, and from 0.054 to 0.037 over all pages (31.20\%). The more complex the layout, the more indispensable both local continuation and global ordering become---precisely where a single flat relation falls short; D\textsuperscript{2}RO's monotonically widening advantage with difficulty thus corroborates the hierarchical local--global dual relation on complex layouts.

\subsection{Generality across Recognition Backends}

We further verify that the reading-order gain is functionally decoupled from the recognition backend: Table~\ref{tab:backends} pairs each DLA frontend with four recognition backends and reports the normalized reading-order Edit Distance across the original scenario and five real-world challenges. Under every recognition backend evaluated, D\textsuperscript{2}RO attains the best reading order among all layout analysis methods: paired with MonkeyOCR, MinerU2.5, and Dolphin-v2, its six-scenario average reading-order Edit Distance is 29.5\%, 24.1\%, and 25.3\% lower than RT-DocLayout, and 31.3\% lower under PaddleOCR-VL-1.5-0.9B. D\textsuperscript{2}RO and the retrained RT-DocLayout baseline are both 33M-scale models, much smaller than the generative parsers. Together with the controlled ablations, the consistent gains across recognition backends support the contribution of the reading-order design.

\subsection{Ablation Study}

We incrementally introduce the three key designs of D\textsuperscript{2}RO on the same end-to-end framework and recognition backend (PaddleOCR-VL-1.5), assessing their contribution to overall parsing quality (Overall) and reading order (RO). The ablation proceeds along three axes: geometric representation (axis-aligned two-point box $\rightarrow$ four-point box), relation modeling (single global relation with global-ordering decode $\rightarrow$ local--global dual relation with the hybrid decoder), and S2R coordination (on/off). In Table~\ref{tab:ablation}, \checkmark{}/-- denotes S2R enabled/disabled and the last row is the full D\textsuperscript{2}RO configuration.

\begin{table*}[tp]
\centering
{\small\renewcommand{\arraystretch}{0.88}
\setlength{\tabcolsep}{0.9mm}
\begin{tabular*}{\textwidth}{@{\extracolsep{\fill}} l l l c c c c c c c c c c c c @{}}
\toprule
\multicolumn{3}{c}{Components} & \multicolumn{2}{c}{Raw} & \multicolumn{2}{c}{Illum.} & \multicolumn{2}{c}{Scan} & \multicolumn{2}{c}{Screen} & \multicolumn{2}{c}{Skew} & \multicolumn{2}{c}{Warp} \\
\cmidrule(lr){1-3}\cmidrule(lr){4-5}\cmidrule(lr){6-7}\cmidrule(lr){8-9}\cmidrule(lr){10-11}\cmidrule(lr){12-13}\cmidrule(lr){14-15}
Loc & Order & S2R & O$\uparrow$ & RO$\downarrow$ & O$\uparrow$ & RO$\downarrow$ & O$\uparrow$ & RO$\downarrow$ & O$\uparrow$ & RO$\downarrow$ & O$\uparrow$ & RO$\downarrow$ & O$\uparrow$ & RO$\downarrow$ \\
\midrule
2-point bbox & Single Relation & -- & 94.17 & 0.042 & 91.67 & 0.056 & 93.25 & 0.045 & 91.65 & 0.059 & 71.52 & 0.221 & 86.24 & 0.105 \\
4-point bbox & Single Relation & -- & 94.16 & 0.043 & 91.80 & 0.053 & 93.25 & 0.048 & 91.62 & 0.056 & 91.73 & 0.053 & 90.11 & 0.064 \\
4-point bbox & Dual Relation & -- & 94.53 & 0.032 & 92.04 & \textbf{0.038} & 93.49 & 0.033 & 90.88 & \textbf{0.040} & 92.18 & \textbf{0.037} & 91.48 & 0.045 \\
4-point bbox & Dual Relation & \checkmark & \textbf{94.55} & \textbf{0.029} & \textbf{92.24} & 0.039 & \textbf{93.69} & \textbf{0.031} & \textbf{91.97} & 0.044 & \textbf{92.24} & \textbf{0.037} & \textbf{91.75} & \textbf{0.043} \\
\bottomrule
\end{tabular*}
}
\caption{Ablation of geometric representation, relation modeling, and S2R coordination. Overall (O$\uparrow$) and Reading Order (RO$\downarrow$).}
\label{tab:ablation}
\end{table*}

\begin{figure*}[t!]
\centering
\includegraphics[width=0.85\textwidth]{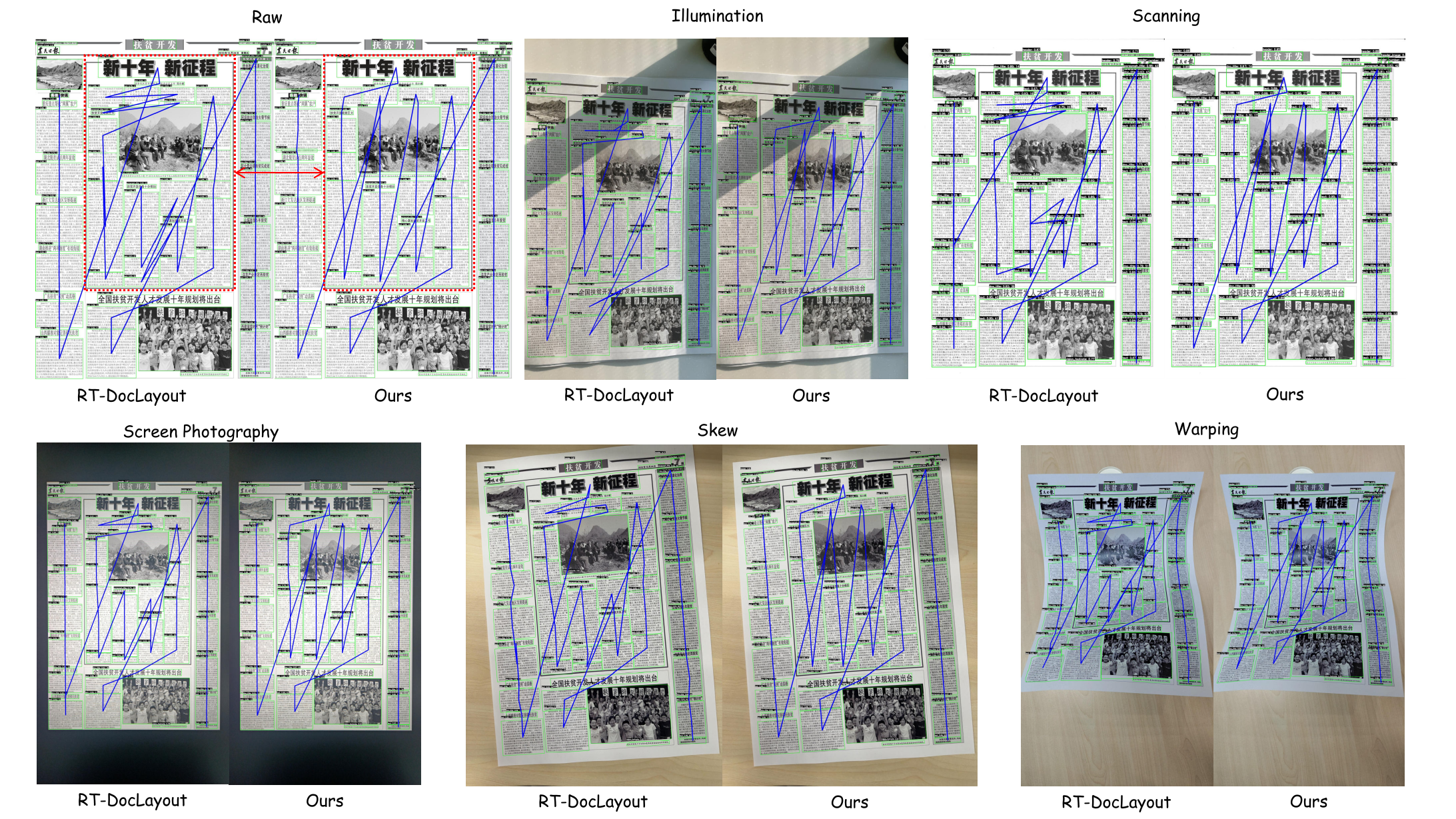}
\caption{Qualitative comparison of predicted reading order (arrows) across the Raw scenario and five real-world challenges. Each group shows, left to right: RT-DocLayout, D\textsuperscript{2}RO.}
\label{fig:qualitative}
\end{figure*}

Each component contributes complementary gains. The four-point box (rows~1$\rightarrow$2) markedly improves geometrically degraded pages: Skew rises from 71.52/0.221 to 91.73/0.053 (Overall/RO) and Warping from 86.24/0.105 to 90.11/0.064, showing that four-point boxes fit the true boundaries of skewed and deformed regions more closely. The local--global dual relation (rows~2$\rightarrow$3) lowers Reading Order across all six scenarios (e.g., Raw 0.043$\rightarrow$0.032, Scanning 0.048$\rightarrow$0.033), showing that it recovers reading order more accurately than a single flat relation. Enabling S2R (rows~3$\rightarrow$4) improves Overall in every scenario and further reduces Reading Order on most (Raw 0.032$\rightarrow$0.029, Scanning 0.033$\rightarrow$0.031); since Overall is a comprehensive metric that also reflects reading order, the clear Overall gains on Illumination and Screen-Photography (Screen 90.88$\rightarrow$91.97) show S2R still improves reading order despite the slight edit-distance rise.

\subsection{Qualitative Analysis}

Figure~\ref{fig:qualitative} visualizes the predicted reading paths of D\textsuperscript{2}RO and the prior best model RT-DocLayout on a representative multi-section newspaper page. RT-DocLayout shows cross-column jumps and interrupted transitions that worsen under the real-world challenges; D\textsuperscript{2}RO instead keeps each article's flow contiguous and orders sections consistently, a manifestation of the local--global dual-relation division of labor.

\FloatBarrier
\section{Conclusion}

In this paper, we propose D\textsuperscript{2}RO, an end-to-end layout-analysis model that formulates reading order via local--global hierarchical dual relations: unlike prior methods that cast reading order as a single permutation or a single global relation, from shared element queries it jointly predicts a local direct-successor relation and a global relative relation---carrying the stepwise continuation and the overall view of reading---which the S2R module unifies, while four-point boxes support relation reasoning under real-world document distortions. Across the Raw scenario and five real-world challenges, D\textsuperscript{2}RO attains the lowest reading-order Edit Distance at every difficulty level, with its advantage widening as layout complexity grows; it also adapts to diverse recognition models and stably improves their document parsing---showing that coordinated local--global hierarchical dual relations more accurately recover the content flow of complex documents.

\bibliographystyle{plainnat}
\bibliography{references}

\clearpage
\beginappendix

\noindent This appendix supplements the main text. It provides the
full derivation of the Successor-to-Relative (S2R) coordination, the complete
local--global structural decoding procedure in algorithmic form, additional
details of the quadrilateral geometry enhancement, the implementation settings,
and the full per-metric, difficulty- and backend-stratified results underlying
Tables~\ref{tab:difficulty} and~\ref{tab:backends}. The extended results are produced under the same
models and the same evaluation protocol as the main text and introduce no
additional training. Notation follows the main text and is
summarized in Table~\ref{tab:appendix-notation}.

\section{Notation and Preliminaries}
\label{app:notation}

\subsection{Symbol Table}

For a self-contained appendix, Table~\ref{tab:appendix-notation} collects the
notation used throughout.

\begin{table}[!h]
\centering
{\small
\begin{tabular*}{\linewidth}{@{\extracolsep{\fill}} c >{\raggedright\arraybackslash}p{0.68\linewidth} @{}}
\toprule
Symbol & Meaning \\
\midrule
$v_i,\ N$ & the $i$-th valid layout element; number of valid elements \\
$o_i$ & annotated absolute reading rank of $v_i$ (a total order) \\
$\mathbf{h}_i$ & decoded representation of the query for $v_i$ \\
$P\in\mathbb{R}^{N\times N}$ & direct-successor scores, $P_{ij}>0\Leftrightarrow o_j=o_i+1$ \\
$R_{\mathrm{comp}}$ & independent global relative relation (antisymmetric) \\
$R_{\mathrm{prop}}$ & propagated relation from the soft closure of $P$ \\
$R$ & S2R-fused global relation, $R=aR_{\mathrm{prop}}+R_{\mathrm{comp}}$ \\
$A,\hat{A}$ & soft adjacency and its row-normalized form \\
$S$ & soft transitive closure $\sum_{k=1}^{K}\lambda^{k-1}\hat{A}^{k}$ \\
$K,\lambda$ & propagation hops; decay factor \\
$a$ & S2R gate scalar ($a$ init $0$, learnable) \\
$\pi,\ C_m$ & output permutation; $m$-th weakly connected component \\
$\mathbf{b}^q,\mathbf{p}_k$ & ten-dim quadrilateral parameters; $k$-th corner \\
$\boldsymbol{\mu},\Sigma$ & mean and covariance of the quad Gaussian \\
$\mathrm{IoU}^g$ & Gaussian overlap (ProbIoU) similarity \\
\bottomrule
\end{tabular*}
}
\caption{Summary of notation.}
\label{tab:appendix-notation}
\end{table}

\subsection{Problem Formalization}

An end-to-end layout analyzer outputs, in a single forward pass, $N$ layout
elements with their localizations. Reading-order prediction must recover, over
these elements, a complete linear sequence $\pi$ consistent with human reading.
The annotation gives a unique total order through the absolute ranks $o_i$.
D\textsuperscript{2}RO does not regress $o_i$ directly; instead it jointly
predicts, from the shared queries, two relations derived from $o_i$---the local
direct successor $P$ and the global relative $R_{\mathrm{comp}}$---and composes
$\pi$ at decoding time.

\section{Derivation of Successor-to-Relative Coordination}
\label{app:s2r}

\subsection{The Ground-Truth Identity}

S2R is motivated by an exact relationship that holds on the ground truth. Let
the annotated reading order define a total order on the $N$ valid elements
through the ranks $o_i$. The ground-truth direct-successor relation is the edge
set
\begin{equation}
E=\{(i,j):o_j=o_i+1\},
\end{equation}
which is precisely a Hamiltonian chain visiting the elements in reading order.
Its transitive closure $E^{\ast}$ contains $(i,j)$ whenever $v_j$ is reachable
from $v_i$ by following successor edges, i.e.
\begin{equation}
(i,j)\in E^{\ast}\ \Longleftrightarrow\ o_i<o_j .
\end{equation}
The right-hand side is exactly the defining condition of the ground-truth
global relative relation $R_{\mathrm{comp}}$. Hence on the ground truth
\begin{equation}
R_{\mathrm{comp}}\ \text{(as a partial order)}\ =\ \text{transitive closure of }P,
\end{equation}
so the global precedence between \emph{any} pair is fully determined by the
local one-step successor structure. S2R turns this identity into a
differentiable operator: rather than letting the two heads learn independently
and risk drift or conflict, it propagates the multi-step precedence implied by
the predicted successor relation into the global evidence.

\subsection{Differentiable Soft Closure}

Boolean reachability is non-differentiable and brittle under a noisy predicted
$P$. S2R replaces it with a smooth surrogate. Starting from the successor
scores, it forms a soft adjacency matrix without self-loops,
\begin{equation}
A=\operatorname{stopgrad}\!\left(\sigma(P)\odot(\mathbf{1}-\mathbf{I})\right),
\end{equation}
and normalizes each row to bound the accumulation of high-outdegree nodes and
spurious edges across hops,
\begin{equation}
\hat{A}_{ij}=\frac{A_{ij}}{\max\!\left(1,\ \sum_{j}A_{ij}\right)} .
\end{equation}
The row denominator is clipped at $1$ so that confident single-successor rows
are left essentially unchanged, while rows with many competing edges are
attenuated. Exact reachability is the Boolean union $\bigcup_{k\ge1}A^{k}$;
S2R approximates it with a finite, decayed power sum
\begin{equation}
S=\sum_{k=1}^{K}\lambda^{k-1}\hat{A}^{k},\qquad 0<\lambda<1,
\end{equation}
which prioritizes short, high-confidence paths (the one-step continuity the
successor head models most reliably) and down-weights long chains whose
accumulated uncertainty grows geometrically. This is a soft approximation of
multi-step precedence, not an exact Boolean closure. Subtracting reachability
in opposite directions restores antisymmetry,
\begin{equation}
R_{\mathrm{prop}}=S-S^{\mathsf{T}},
\end{equation}
so $R_{\mathrm{prop},ij}>0$ when $v_i$ is more likely to reach $v_j$ than the
reverse. This is the portion of the global precedence that is determined by the
local successor structure.

\subsection{Stop-Gradient and the Gated Residual}

Two design choices make the coordination safe. First, the adjacency is detached
(\(\operatorname{stopgrad}\)) so that the global-relation loss acting on the
fused matrix $R$ does not back-propagate into the successor head. The successor
head is therefore supervised \emph{only} by the successor loss and keeps a clean
one-step semantics, while still contributing its scores to the global evidence
in the forward pass. Second, the propagated term is added through a gated
residual,
\begin{equation}
R=a\,R_{\mathrm{prop}}+R_{\mathrm{comp}},
\end{equation}
with the scalar gate $a$ initialized to zero. At initialization $R=R_{\mathrm{comp}}$,
so training starts identically to the independent global head (the model
without S2R); the gate opens only as the successor relation becomes reliable
enough that $R_{\mathrm{prop}}$ reduces the global loss. This yields an automatic
curriculum without a manual warm-up: early in training the successor scores are
near-random, $\sigma(P)\approx0.5$, $\hat{A}$ is near-uniform, its soft closure
is nearly symmetric, and $R_{\mathrm{prop}}\approx0$; the propagated term is thus
inert until $P$ acquires directionality. Because both $R_{\mathrm{prop}}$ and
$R_{\mathrm{comp}}$ are antisymmetric, $R$ is antisymmetric by construction, and
the downstream loss and decoding are unchanged.

\subsection{Matrix-Level Comparison with Single-Relation Modeling}

\begin{figure*}[t]
\centering
\includegraphics[width=\textwidth]{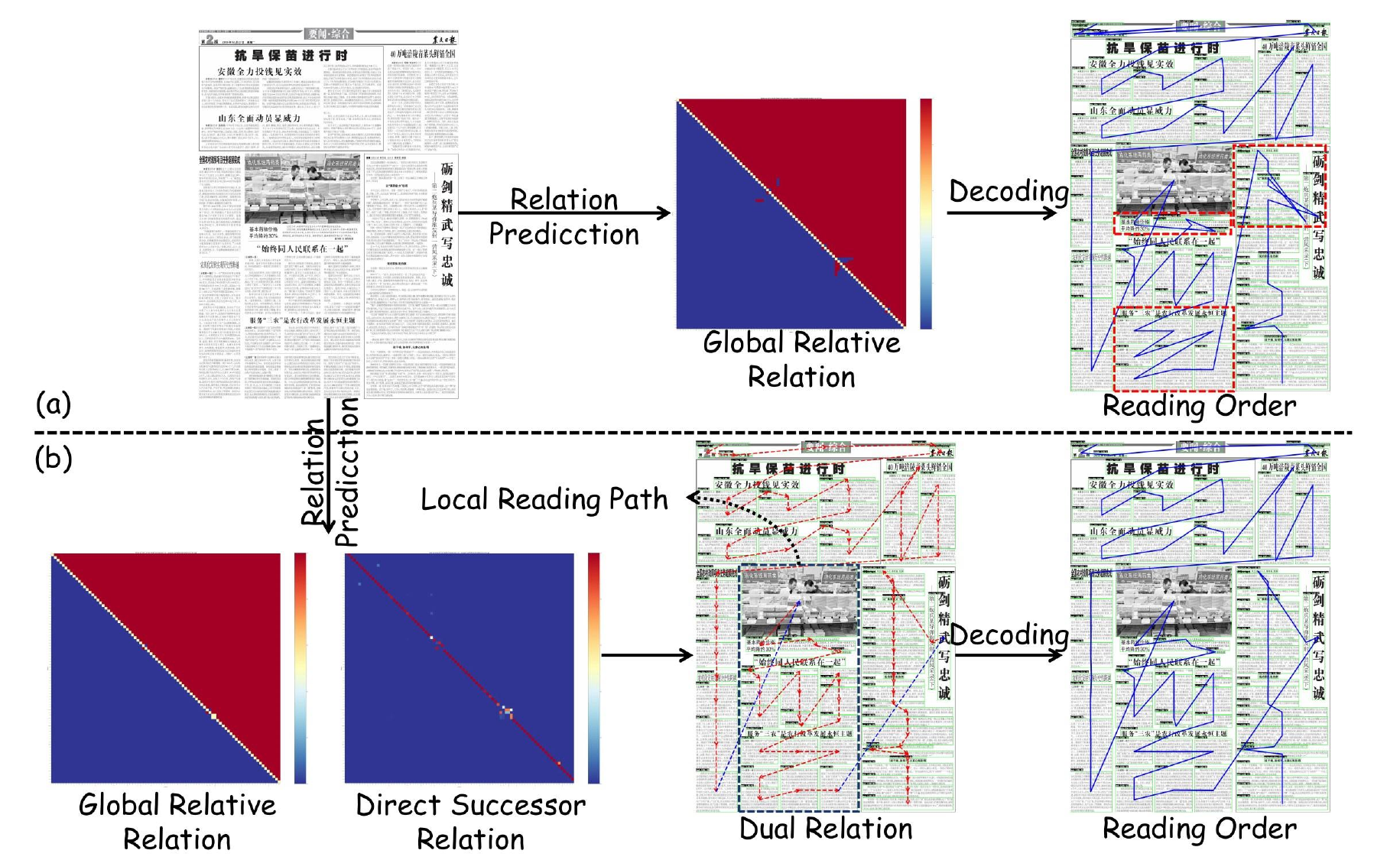}
\caption{Relation matrices of a single-relation baseline (a, top) versus
D\textsuperscript{2}RO (b, bottom) on the same page. The single relation
conflates hierarchical structure into one matrix and accrues noise, causing local
ordering errors; in contrast, D\textsuperscript{2}RO's global relative matrix is
cleaner owing to the hierarchical design and S2R, while its sparse
direct-successor matrix encodes the correct local reading paths rather than
erroneous predictions. The single-relation prediction is incorrect, whereas
D\textsuperscript{2}RO is fully correct.}
\label{fig:matrix-compare}
\end{figure*}

Figure~\ref{fig:matrix-compare} contrasts the relation matrices of a
single-relation baseline (top, (a)) with those of D\textsuperscript{2}RO
(bottom, (b)) on the same page. A single relation must encode the entire
reading order in one global comparison matrix; lacking a dedicated mechanism for
the hierarchical, chain-like local structure, it absorbs that structure into the
same matrix and accumulates noise, which surfaces as localized ordering errors
(spurious off-diagonal activations in panel~(a)) and ultimately an incorrect
predicted order.

D\textsuperscript{2}RO factorizes the problem into two complementary matrices.
The global relative matrix $R_{\mathrm{comp}}$ (bottom left) is markedly cleaner:
the explicit hierarchical relation together with the S2R soft closure, which
injects transitive successor evidence, suppresses the ambiguous entries that the
single-relation model is forced to guess, so the global ordering is both less
noisy and more accurate. The direct-successor matrix $P$ (bottom right) is
intentionally sparse: the direct-successor relation links only reading-adjacent
regions, so the vast majority of region pairs are legitimately non-successors.
Its activated entries trace out the individual local reading paths, and its
near-empty entries are therefore not missing or erroneous predictions but the
faithful signature of those paths. Combining the two,
D\textsuperscript{2}RO recovers the fully correct order where the single-relation
model fails.

\subsection{Complexity}

S2R consists entirely of dense matrix operations. Building $A$ and the row
normalization are $O(N^2)$; the soft closure
$S=\sum_{k=1}^{K}\lambda^{k-1}\hat{A}^{k}$ is accumulated by maintaining a running
power term $P$ (initialized to $\hat{A}$) and iterating $P\leftarrow\lambda\,\hat{A}P$,
$S\leftarrow S+P$ for $K-1$ steps, each a single $N\times N$ matrix product, for
$O(KN^{3})$; the opposite-direction subtraction is $O(N^2)$. With $N\le300$ and
$K=3$ this cost is negligible relative to the backbone and decoder and runs in
parallel across the batch. S2R adds no learnable weight matrix; its only new
parameter is the scalar gate $a$.

\section{Local--Global Structural Decoding}
\label{app:decode}

Decoding recovers a single complete permutation $\pi$ over all valid elements
while preserving the division of labor between the two relations: the local
successor relation provides the backbone, and the global relation only resolves
what the successor structure leaves undetermined. Algorithm~\ref{alg:decode}
lists the full procedure.

\begin{figure*}[t]
\centering
\begin{minipage}{0.82\textwidth}
\footnotesize
\hrule
\smallskip
\begin{tabbing}
xxx\=xx\=xx\=xx\=\kill
\textbf{Input:} successor scores $P$, global relation $R$, elements $\mathcal{V}=\{v_1,\dots,v_N\}$ \\
\textbf{Output:} reading-order permutation $\pi$ \\[2pt]
\textit{// 1. High-confidence successor graph} \\
$\mathcal{E}\leftarrow\{(i,j):\sigma(P_{ij})>0.5,\ i\neq j\}$ \\
\textit{// 2. Make acyclic} \\
\textbf{while} $G=(\mathcal{V},\mathcal{E})$ contains a cycle $c$: \\
\> remove from $\mathcal{E}$ the edge on $c$ with smallest $\sigma(P_{ij})$ \\
\textit{// 3. Weakly connected components} \\
$\{C_1,\dots,C_M\}\leftarrow\textsc{ConnComp}(G)$ \\
\textit{// 4. Global precedence votes} \\
\textbf{for} $j=1$ \textbf{to} $N$:\quad $u_j\leftarrow\sum_i\sigma(R_{ij})$ \\
\textit{// 5. Intra-component topological sort} \\
\textbf{for} each component $C_m$: \\
\> in-degrees from $\mathcal{E}$ restricted to $C_m$;\ \ $\pi_m\leftarrow[\,]$ \\
\> $Q\leftarrow\{v\in C_m:\deg^{-}(v)=0\}$ \\
\> \textbf{while} $Q\neq\emptyset$: \\
\> \> \textbf{if} $|Q|=1$:\ \ $v\leftarrow$ the element of $Q$ \\
\> \> \textbf{else}:\ \ $v\leftarrow\arg\min_{c\in Q}\big|\{c'\in Q:R_{c'c}>0\}\big|$ \\
\> \> append $v$ to $\pi_m$; remove $v$; update successor in-degrees \\
\textit{// 6. Order components by mean vote} \\
sort $\{C_m\}$ ascending by $\overline{u}_{C_m}=\tfrac{1}{|C_m|}\sum_{j\in C_m}u_j$ \\
\textit{// 7. Concatenate} \\
$\pi\leftarrow$ concatenate $\pi_m$ in sorted component order;\ \ \textbf{return} $\pi$
\end{tabbing}
\hrule
\end{minipage}
\caption{Local--Global Structural Decoding.}
\label{alg:decode}
\end{figure*}

\paragraph{Remarks.}
The successor graph is the primary structure: steps~1--2 turn the predicted
one-step edges into a directed acyclic graph by greedily discarding the least
confident edge on each detected cycle, and step~5 runs Kahn's topological sort
driven solely by successor in-degrees. The global relation $R$ enters only at
two points where the successor structure is silent. Within a component, when
more than one element simultaneously has zero remaining in-degree, the successor
graph cannot decide which comes first; the decoder then selects the candidate
that $R$ ranks earliest, i.e.\ the one preceded by the fewest of the competing
candidates under $R$. Across components, which have no successor edges linking
them, ordering falls entirely to the global relation through the per-element
precedence vote $u_j=\sum_i\sigma(R_{ij})$, the expected number of predecessors;
components are sorted by the mean vote of their elements. The weakly connected
components are not predicted groups or semantic blocks: they emerge naturally
from the learned successor edges, and no block-boundary annotation is used at
any stage.

\subsection{Completeness Guarantee}

The decoder always outputs a single complete permutation covering all $N$ valid
elements, regardless of the shape of the predicted successor graph. The greedy
cycle removal in step~2 makes $G$ a directed acyclic graph, so the Kahn
topological sort in steps~5 exhausts every node within each component (an
acyclic DAG always has a zero-in-degree node and removes at least one per step);
steps~6--7 concatenate the per-component sequences by their global votes into one
sequence. Hence whether the successor graph forms one or many weakly connected
components, the output is always a single linear sequence $\pi$ over all
elements.

We emphasize that local--global is a division at the \emph{modeling} level, not
a partition of the task or the ground truth. The ground-truth reading order is
the unique total order $o_i$, whose successor graph is exactly one Hamiltonian
chain (Appendix~\ref{app:s2r}); D\textsuperscript{2}RO never assumes multiple
ground-truth paths or blocks. Multiple components are only a shape the
\emph{predicted} successor graph may take at inference: when the model is not
confident enough about certain cross-region transitions
($\sigma(P)\le0.5$) and does not force an edge, the successor graph naturally
breaks into high-confidence fragments. Decoding exploits this shape---using the
high-confidence fragments as a backbone and the global relation $R$ to bridge
ambiguity between and within fragments---rather than treating the breaks as
errors.

\subsection{Complexity}

Let $|\mathcal{E}|$ be the number of successor edges. Building the
high-confidence graph is $O(N^2)$; cycle removal detects a cycle by DFS and
deletes one edge per cycle, at worst $O(|\mathcal{E}|\,(N+|\mathcal{E}|))$, but
in practice cycles are rare (high-confidence successors are near-chain);
connected components are $O(N+|\mathcal{E}|)$; the global vote $u_j$ is $O(N^2)$;
intra-component topological sort with tie-breaking compares $R$ over the
candidate set $Q$ and is $O(N^2)$ overall; component sorting is $O(M\log M)$.
The total is $O(N^2)$, negligible for $N\le300$, and the decoding is
deterministic with no sampling.

\section{Quadrilateral Geometry Enhancement}
\label{app:quad}

\subsection{Ten-Dimensional Parameterization}

Each layout element is localized by a quadrilateral encoded as a
ten-dimensional center--corner vector
\begin{equation}
\mathbf{b}^{q}=[c_x,c_y,\Delta x_1,\Delta y_1,\Delta x_2,\Delta y_2,
\Delta x_3,\Delta y_3,\Delta x_4,\Delta y_4],
\end{equation}
where $(c_x,c_y)$ is the region center in normalized page coordinates and each
$(\Delta x_k,\Delta y_k)$ places a corner relative to the center, giving the
four corners $\mathbf{p}_k=(c_x+\Delta x_k,\,c_y+\Delta y_k)$. This is a strict
generalization of an axis-aligned box: constraining the four offsets to a
rectangle recovers the standard four-parameter box, so the representation
degrades gracefully on regular pages. For deformable attention, the quadrilateral
is reduced to its enclosing axis-aligned rectangle $(c_x,c_y,w,h)$ only to supply
reference points for feature sampling; the relation heads operate on the query
features and are unaffected by the coordinate dimension, so the geometry
enhancement and the dual-relation modeling are orthogonal.

\subsection{Differentiable Gaussian Overlap}

Training the quadrilateral end-to-end with a polygon IoU would require
non-differentiable polygon clipping. Following the probabilistic-IoU
formulation~\citep{llerena2021probiou}, each quad is instead cast as a
two-dimensional Gaussian whose mean is the center and whose covariance is the
scatter of its corners,
\begin{equation}
\begin{aligned}
g(\mathbf{b}^{q})&=\mathcal{N}(\boldsymbol{\mu},\Sigma),\quad
\boldsymbol{\mu}=(c_x,c_y),\\
\Sigma&=\tfrac{1}{4}\sum_{k=1}^{4}(\mathbf{p}_k-\boldsymbol{\mu})(\mathbf{p}_k-\boldsymbol{\mu})^{\!\top}.
\end{aligned}
\end{equation}
The overlap between two quads is then scored through the Bhattacharyya distance
$B_{ij}$ between their Gaussians,
\begin{equation}
\mathrm{IoU}^{g}_{ij}=1-\sqrt{1-e^{-B_{ij}}},
\end{equation}
which is smooth and fully differentiable. This single overlap surrogate is used
consistently for the Hungarian matching cost, the geometric regression loss, and
the quality target of the classification (varifocal) loss, so matching and
supervision share one geometric criterion.

\subsection{Random Perspective Augmentation}

To learn geometrically robust four-point localization, a random perspective
transform is applied directly to the four corners of every element, together
with a consistent update of its enclosing box and reading-order annotation. This
synthesizes the skew and warping observed on photographed and scanned pages and
supervises the corner offsets to follow the true element boundary rather than an
axis-aligned approximation. The augmentation is intrinsic to the four-point
representation: an axis-aligned detector has no four corners to transform.

\section{Implementation Details}
\label{app:impl}

\subsection{Architecture}

D\textsuperscript{2}RO is built on a query-based real-time detection
transformer~\citep{zhao2024rtdetr}. The backbone is a hierarchical convolutional encoder whose last
three stages feed a hybrid encoder (hidden width $256$) that fuses multi-scale
features. The decoder has six layers with hidden dimension $256$ and $300$
object queries over $25$ layout categories; images are evaluated at
$800\times800$. Each retained query carries the box/class heads together with
two independently parameterized bilinear relation heads (global relative and
direct successor) with head size $64$. The full model has $33.73$M parameters,
reported as a $33$M-scale model in the main comparison, as is RT-DocLayout. It
is initialized from the public PP-DocLayout\_plus-L detector, and the S2R module
and both relation heads are the only reading-order-specific additions.

\subsection{Reading-Order and Geometry Hyperparameters}

The quadrilateral head uses the ten-dimensional parameterization ($\texttt{num\_coords}=10$).
S2R accumulates $K=3$ propagation hops with decay $\lambda=0.5$; the gate $a$ in
$R=a\,R_{\mathrm{prop}}+R_{\mathrm{comp}}$ is initialized to $0$ and the residual
coefficient on $R_{\mathrm{comp}}$ is fixed to $1$ so the independent global head
is never scaled away. At decoding, successor edges are kept when
$\sigma(P_{ij})>0.5$. The random perspective augmentation is applied with
probability $0.3$.

\subsection{Optimization}

Hungarian matching uses classification, quadrilateral-coordinate, and
geometric-overlap costs with weights $2$, $5$, and $2$; the reading-order
relations do not participate in matching and are supervised only on the matched
pairs. The training objective weights the loss terms as summarized in
Table~\ref{tab:appendix-loss}. The same relation supervision is applied to the
intermediate decoder layers (auxiliary losses), and a varifocal classification
loss uses the Gaussian-overlap quality target of Appendix~\ref{app:quad}. The
model is optimized with AdamW (weight decay $10^{-4}$) at a base learning rate
of $4\times10^{-4}$, held constant after a linear warm-up over the first $100$
iterations (start factor $0.001$), with gradient-norm clipping at $0.1$, for
$200$ epochs at batch size $8$, and an exponential moving average of the weights
(decay $0.9999$) is used for evaluation.

\begin{table}[t]
\centering
\begin{tabular*}{\linewidth}{@{\extracolsep{\fill}} l l c @{}}
\toprule
Symbol & Term & Weight \\
\midrule
$\lambda_{\mathrm{cls}}$ & Classification & 1 \\
$\lambda_{\mathrm{coord}}$ & Quadrilateral coordinate & 5 \\
$\lambda_{\mathrm{geo}}$ & Geometric overlap & 2 \\
$\lambda_{\mathrm{rel}}$ & Global relative relation & 10 \\
$\lambda_{\mathrm{succ}}$ & Direct successor relation & 3 \\
\bottomrule
\end{tabular*}
\caption{Loss weights in the joint objective.}
\label{tab:appendix-loss}
\end{table}

\subsection{Training Data and Augmentation}

Training uses a corpus of roughly $38$k manually annotated pages over $25$
layout categories, each page carrying element-level boundaries and an absolute
reading-order annotation. Training augmentation combines photometric distortion,
random expansion and cropping, the random perspective transform of
Appendix~\ref{app:quad} (probability $0.3$), and multi-scale resizing to a square
side randomly drawn from $\{672,\dots,928\}$; evaluation resizes to
$800\times800$. The controlled comparison setting, evaluation sets, metrics, and
compute environment are detailed in the evaluation protocol of
Appendix~\ref{app:exp}.

\section{Experimental Setup and Full Results}
\label{app:exp}

This section reports the experimental design and full-metric result tables that
the main text condenses for space. The overlapping ``Reading Order'' column
equals the corresponding main-text table cell for cell; the remaining columns
report official metrics omitted from the main text. No model is retrained.

\subsection{Protocol}

\paragraph{Comparison setting.} As a controlled architectural comparison,
RT-DocLayout is retrained on exactly the same training corpus, initialization
(PP-DocLayout\_plus-L), and optimization schedule as D\textsuperscript{2}RO,
isolating architecture from data and training recipe; the other layout
analyzers---DocLayout-YOLO~\citep{zhao2024doclayoutyolo}, MinerU2.5~\citep{niu2025mineru25},
Dolphin-v2~\citep{feng2025dolphin}, and PP-DocLayoutV2~\citep{ppdoclayoutv2}---use
their official public weights under an identical recognition backend and
evaluation protocol.

\paragraph{Evaluation sets.} OmniDocBench~v1.5 provides the $1{,}355$-page
\emph{Raw} scenario; Real5-OmniDocBench physically reconstructs the same pages
under five real-world scenarios (Scanning, Skew, Warping, Screen-Photography,
Illumination), giving six evaluation conditions in page-level correspondence.

\paragraph{Metrics.} The primary metrics are the official normalized
reading-order Edit Distance (lower is better) and the official Overall parsing
score (higher is better); the main text lists only these two. The appendix adds
the remaining official metrics---text Edit Distance, formula CDM, table TEDS, and
table TEDS-S.

\paragraph{Difficulty tiers.} Pages are split by the number of elements
participating in reading-order evaluation, \texttt{ro\_count}: Easy ($1$--$10$),
Middle ($11$--$20$), Hard ($>20$).

\paragraph{Compute.} All models are trained on eight NVIDIA A800-80GB GPUs;
evaluation is at $800\times800$ and decoding is deterministic.

\subsection{Full Main Results by Difficulty}

The six tables that follow give, for each of the six evaluation conditions with the
recognition backend fixed to PaddleOCR-VL-1.5~\citep{ppdoclayoutv2}, the full metrics over
$6$ layout models $\times$ \{All, Easy, Middle, Hard\}. The Reading-Order column
is the full version of Table~\ref{tab:difficulty} and matches it cell for
cell; the remaining columns report official metrics omitted from the main text
for space. Bold \textbf{D\textsuperscript{2}RO} is
our method.

\paragraph{Reading across the difficulty tables.} Two trends recur across the
six conditions. First, the reading-order advantage of D\textsuperscript{2}RO
grows with page complexity: the margin over the strongest baseline is smallest
on the Easy tier, where a top-to-bottom scan already approximates the human
order, and largest on the Hard tier, where many elements and multi-column or
float-heavy layouts make local adjacency alone insufficient and the global
relation becomes decisive. Second, the advantage is preserved---and typically
widens---as the input degrades from \emph{Raw} toward Screen-Photography and
Warping, indicating that the local--global decoding does not depend on clean
page geometry. Meanwhile the recognition-oriented metrics (text Edit Distance,
formula CDM, and the two table TEDS variants) stay on par with the strongest
baseline, so the reading-order gain is not obtained at the expense of
downstream parsing quality.

\subsection{Full Results by Recognition Backend}

To verify that the reading-order gain is decoupled from the recognition
backend, each layout model is paired with four recognition backends (Dolphin-v2,
MinerU2.5, MonkeyOCR-pro-3B~\citep{li2025monkeyocr}, PaddleOCR-VL-1.5) and evaluated on all six
conditions. In each of the six tables that follow the ``Read-Order'' column is the
full version of Table~\ref{tab:backends} and matches it
cell for cell. Bold \textbf{D\textsuperscript{2}RO} is our method.

\paragraph{Reading across the backend tables.} D\textsuperscript{2}RO
consistently attains the lowest reading-order Edit Distance under all four
recognition backends, and the ordering of the layout models is preserved as the
backend changes. The gain therefore originates in the layout stage rather than
in a particular recognizer, consistent with the backend-agnostic design of the
reading-order heads: the two relations are read out from the layout queries and
never see the recognizer's text.

\section{Qualitative Analysis}
\label{app:qual}

\begin{figure*}[tp]
\centering
\includegraphics[height=0.88\textheight]{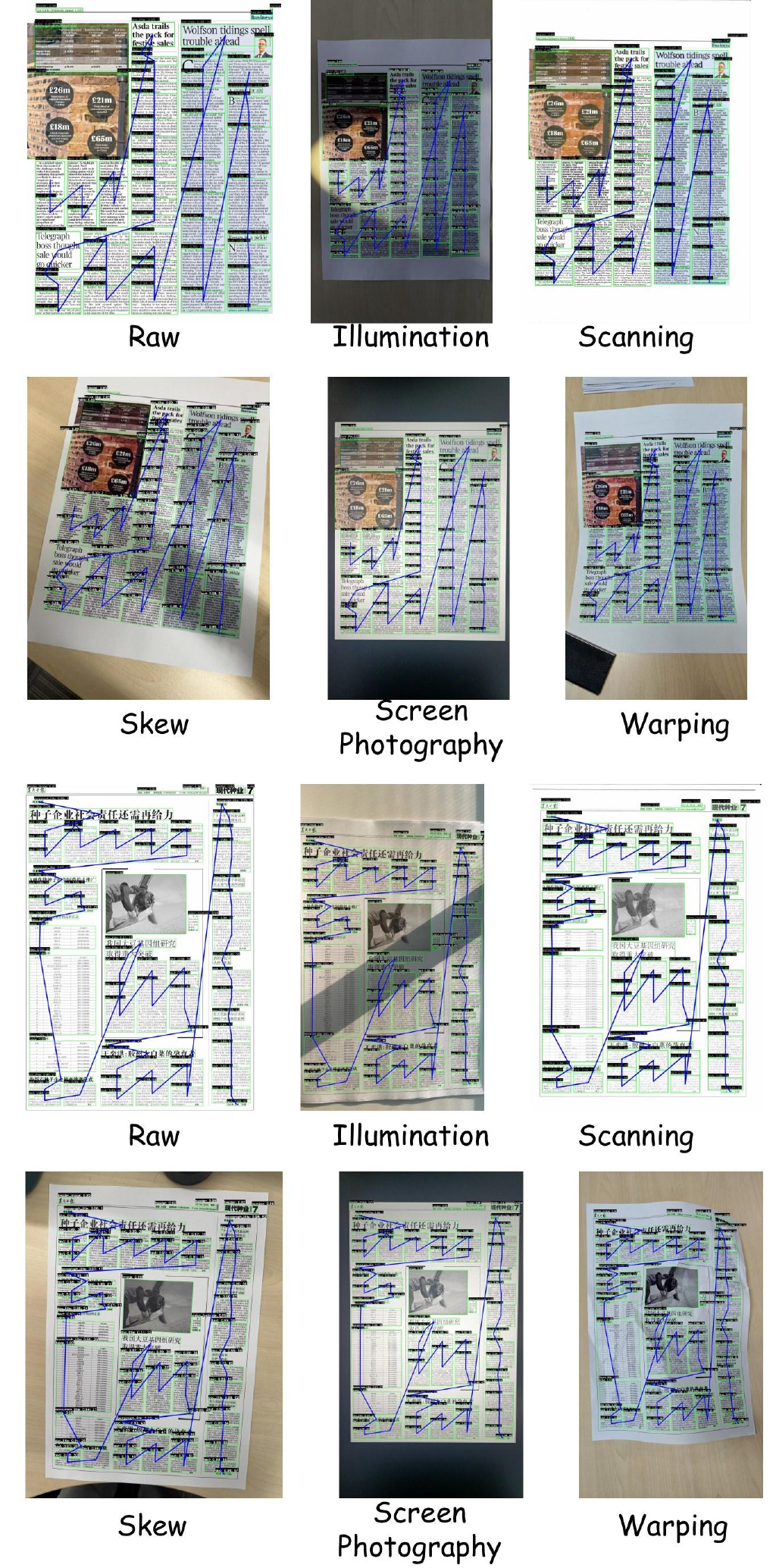}
\caption{D\textsuperscript{2}RO's predicted reading order on a newspaper page
across the six scenarios (Raw and the five Real5 degradations).}
\label{fig:qual-success}
\end{figure*}

\begin{figure*}[tp]
\centering
\includegraphics[height=0.88\textheight]{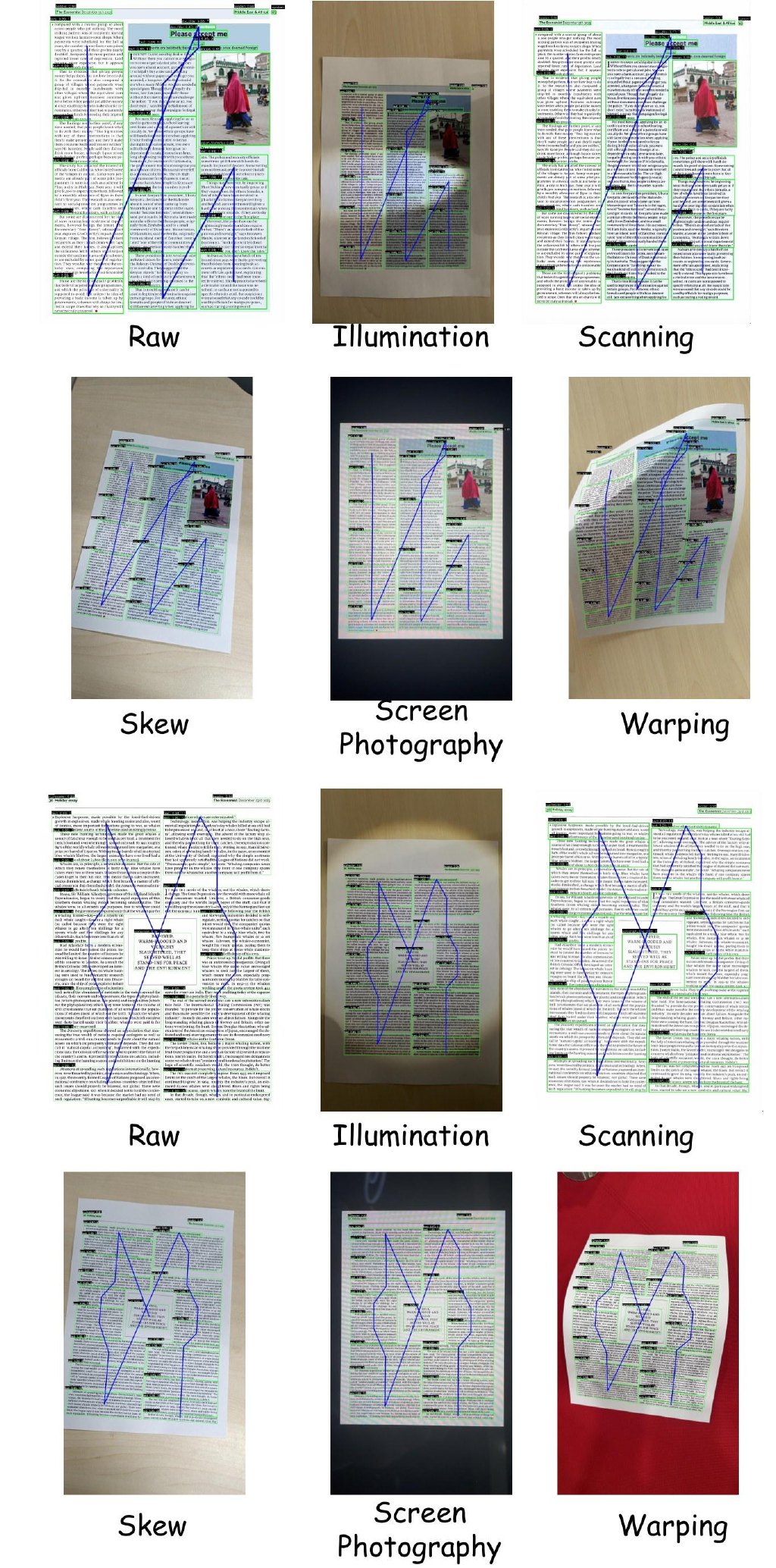}
\caption{D\textsuperscript{2}RO's predicted reading order on a magazine page
across the six scenarios (Raw and the five Real5 degradations).}
\label{fig:qual-magazine}
\end{figure*}

\begin{figure*}[tp]
\centering
\includegraphics[height=0.88\textheight]{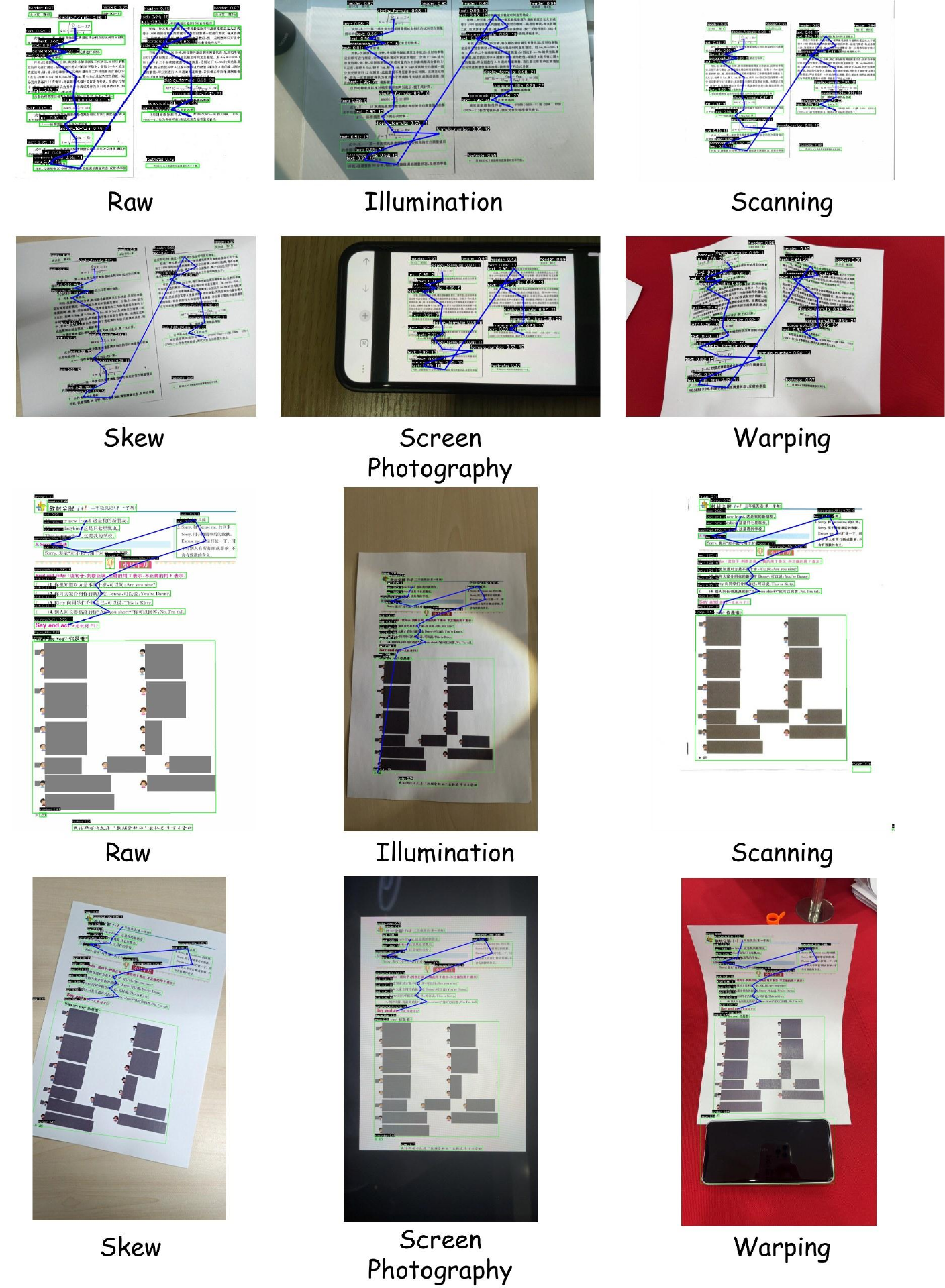}
\caption{D\textsuperscript{2}RO's predicted reading order on a book / textbook
page across the six scenarios (Raw and the five Real5 degradations).}
\label{fig:qual-book}
\end{figure*}

\begin{figure*}[tp]
\centering
\includegraphics[height=0.88\textheight]{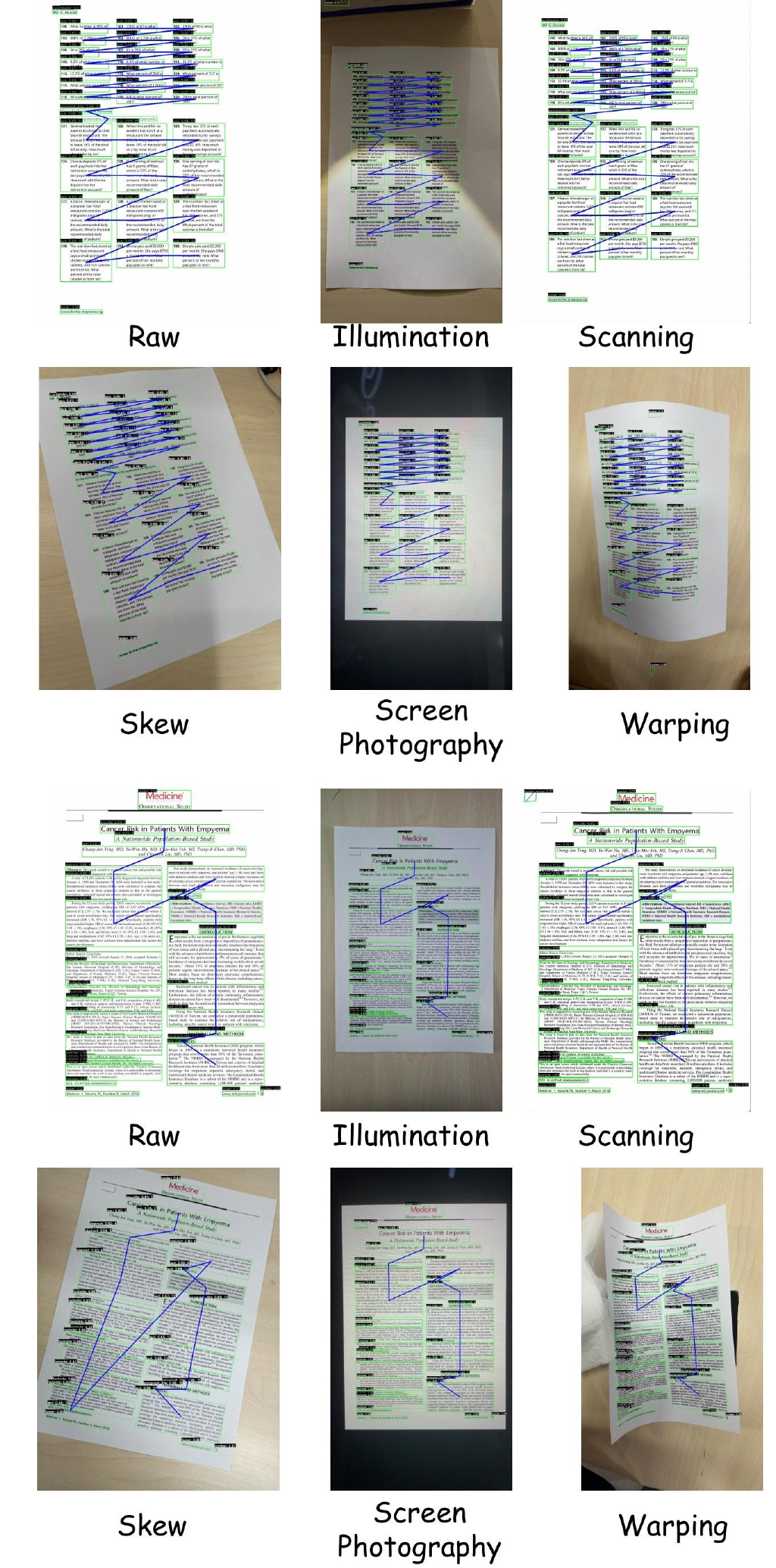}
\caption{D\textsuperscript{2}RO's predicted reading order on a research-report /
academic-paper page across the six scenarios (Raw and the five Real5
degradations).}
\label{fig:qual-report}
\end{figure*}

We provide additional qualitative visualizations to complement Figure~\ref{fig:qualitative}.
Figures~\ref{fig:qual-success}--\ref{fig:qual-report} show
D\textsuperscript{2}RO's predicted reading order on four layout families---a
newspaper page, a magazine spread, a book/textbook page, and a report/paper
page---each across the six scenarios (Raw and the five Real5 degradations), with
the predicted reading order (numbered arrows) overlaid on the page image. Across
all families and degradation conditions, D\textsuperscript{2}RO recovers a
coherent reading order that matches the human annotation, confirming its
precision and robustness on diverse document layouts and capture conditions.

\clearpage

\begin{table*}[tp]
\centering
{\footnotesize
\setlength{\tabcolsep}{3.0pt}
\begin{tabular*}{\textwidth}{@{\extracolsep{\fill}} c l r r r r r r @{}}
\toprule
Tier & Layout Model & Text-Edit$\downarrow$ & Formula-CDM$\uparrow$ & Table-TEDS$\uparrow$ & Table-TEDS-S$\uparrow$ & Read-Order$\downarrow$ & Overall$\uparrow$ \\
\midrule
\multirow{6}{*}{All}
 & DocLayout-YOLO & 0.127 & 88.74 & 85.83 & 88.59 & 0.169 & 87.29 \\
 & MinerU2.5 & 0.046 & 87.57 & 90.92 & 93.87 & 0.051 & 91.31 \\
 & Dolphin-v2 & 0.049 & 87.60 & 88.36 & 91.45 & 0.060 & 90.36 \\
 & PP-DocLayoutV2 & 0.034 & 92.09 & 92.03 & 94.94 & 0.042 & 93.56 \\
 & RT-DocLayout & 0.035 & \textbf{94.16} & \textbf{92.68} & \textbf{95.72} & 0.042 & 94.46 \\
 & \textbf{D\textsuperscript{2}RO} & \textbf{0.030} & 93.94 & \textbf{92.68} & 95.62 & \textbf{0.029} & \textbf{94.55} \\
\midrule
\multirow{6}{*}{Easy}
 & DocLayout-YOLO & 0.185 & 85.20 & 83.60 & 85.76 & 0.179 & 83.44 \\
 & MinerU2.5 & 0.047 & 88.76 & 92.40 & 94.98 & 0.034 & 92.15 \\
 & Dolphin-v2 & 0.058 & 84.44 & 87.72 & 90.59 & 0.048 & 88.77 \\
 & PP-DocLayoutV2 & 0.037 & 91.22 & 92.40 & 94.91 & 0.021 & 93.32 \\
 & RT-DocLayout & 0.036 & \textbf{93.69} & 92.72 & 95.46 & 0.022 & \textbf{94.27} \\
 & \textbf{D\textsuperscript{2}RO} & \textbf{0.033} & 92.82 & \textbf{93.19} & \textbf{95.70} & \textbf{0.017} & 94.25 \\
\midrule
\multirow{6}{*}{Middle}
 & DocLayout-YOLO & 0.093 & 90.96 & 88.42 & 91.80 & 0.127 & 90.03 \\
 & MinerU2.5 & 0.043 & 85.69 & 89.85 & 93.04 & 0.047 & 90.42 \\
 & Dolphin-v2 & 0.031 & 87.85 & 89.09 & 92.30 & 0.051 & 91.28 \\
 & PP-DocLayoutV2 & 0.028 & 91.19 & 91.14 & 94.29 & 0.046 & 93.19 \\
 & RT-DocLayout & 0.027 & \textbf{94.30} & \textbf{92.09} & 95.36 & 0.039 & \textbf{94.55} \\
 & \textbf{D\textsuperscript{2}RO} & \textbf{0.024} & 93.35 & \textbf{92.09} & \textbf{95.51} & \textbf{0.030} & 94.36 \\
\midrule
\multirow{6}{*}{Hard}
 & DocLayout-YOLO & 0.055 & 88.71 & 89.03 & 92.80 & 0.204 & 90.74 \\
 & MinerU2.5 & 0.046 & 88.55 & 87.45 & 91.30 & 0.092 & 90.46 \\
 & Dolphin-v2 & 0.053 & 89.01 & 89.31 & 93.03 & 0.096 & 91.00 \\
 & PP-DocLayoutV2 & 0.039 & 93.31 & 92.44 & 96.36 & 0.081 & 93.95 \\
 & RT-DocLayout & 0.042 & 94.28 & \textbf{93.76} & \textbf{97.46} & 0.088 & \textbf{94.63} \\
 & \textbf{D\textsuperscript{2}RO} & \textbf{0.031} & \textbf{95.05} & 91.97 & 95.52 & \textbf{0.051} & \textbf{94.63} \\
\bottomrule
\end{tabular*}}
\caption{OmniDocBench v1.5 (Raw): full metrics by difficulty.}
\label{tab:f-raw}
\end{table*}

\begin{table*}[tp]
\centering
{\footnotesize
\setlength{\tabcolsep}{3.0pt}
\begin{tabular*}{\textwidth}{@{\extracolsep{\fill}} c l r r r r r r @{}}
\toprule
Tier & Layout Model & Text-Edit$\downarrow$ & Formula-CDM$\uparrow$ & Table-TEDS$\uparrow$ & Table-TEDS-S$\uparrow$ & Read-Order$\downarrow$ & Overall$\uparrow$ \\
\midrule
\multirow{6}{*}{All}
 & DocLayout-YOLO & 0.163 & 84.24 & 83.00 & 86.77 & 0.228 & 83.65 \\
 & MinerU2.5 & 0.059 & 86.06 & 87.74 & 91.75 & 0.059 & 89.29 \\
 & Dolphin-v2 & 0.201 & 69.40 & 49.09 & 51.82 & 0.123 & 66.15 \\
 & PP-DocLayoutV2 & 0.048 & 89.83 & 87.33 & 91.18 & 0.056 & 90.80 \\
 & RT-DocLayout & 0.045 & \textbf{91.90} & \textbf{89.32} & \textbf{93.71} & 0.052 & 92.22 \\
 & \textbf{D\textsuperscript{2}RO} & \textbf{0.043} & 91.71 & 89.27 & 93.24 & \textbf{0.039} & \textbf{92.24} \\
\midrule
\multirow{6}{*}{Easy}
 & DocLayout-YOLO & 0.221 & 77.29 & 80.73 & 84.30 & 0.209 & 78.64 \\
 & MinerU2.5 & 0.060 & 83.79 & 88.71 & 92.02 & 0.038 & 88.83 \\
 & Dolphin-v2 & 0.186 & 71.13 & 49.49 & 51.65 & 0.072 & 67.34 \\
 & PP-DocLayoutV2 & 0.045 & 87.29 & 88.39 & 91.69 & 0.030 & 90.39 \\
 & RT-DocLayout & \textbf{0.042} & 90.63 & \textbf{90.39} & \textbf{94.52} & 0.026 & 92.26 \\
 & \textbf{D\textsuperscript{2}RO} & \textbf{0.042} & \textbf{92.10} & 89.44 & 93.02 & \textbf{0.025} & \textbf{92.44} \\
\midrule
\multirow{6}{*}{Middle}
 & DocLayout-YOLO & 0.116 & 87.45 & 86.67 & 90.81 & 0.181 & 87.50 \\
 & MinerU2.5 & 0.044 & 85.20 & 88.16 & \textbf{92.67} & 0.048 & 89.66 \\
 & Dolphin-v2 & 0.209 & 66.17 & 44.84 & 47.74 & 0.130 & 63.39 \\
 & PP-DocLayoutV2 & 0.040 & 90.03 & 85.42 & 89.83 & 0.061 & 90.50 \\
 & RT-DocLayout & 0.036 & \textbf{91.12} & 87.48 & 91.64 & 0.050 & 91.67 \\
 & \textbf{D\textsuperscript{2}RO} & \textbf{0.034} & 90.71 & \textbf{88.29} & 92.45 & \textbf{0.042} & \textbf{91.85} \\
\midrule
\multirow{6}{*}{Hard}
 & DocLayout-YOLO & 0.108 & 85.12 & 84.13 & 87.92 & 0.331 & 86.15 \\
 & MinerU2.5 & 0.079 & 87.90 & 83.18 & 88.83 & 0.115 & 87.73 \\
 & Dolphin-v2 & 0.220 & 71.34 & 56.34 & 60.84 & 0.217 & 68.57 \\
 & PP-DocLayoutV2 & 0.063 & 90.99 & 87.22 & 92.04 & 0.101 & 90.63 \\
 & RT-DocLayout & 0.064 & \textbf{93.25} & 89.00 & 94.89 & 0.106 & 91.94 \\
 & \textbf{D\textsuperscript{2}RO} & \textbf{0.054} & 92.36 & \textbf{90.66} & \textbf{95.73} & \textbf{0.064} & \textbf{92.53} \\
\bottomrule
\end{tabular*}}
\caption{Real5-OmniDocBench (Illumination): full metrics by difficulty.}
\label{tab:f-illum}
\end{table*}

\begin{table*}[tp]
\centering
{\footnotesize
\setlength{\tabcolsep}{3.0pt}
\begin{tabular*}{\textwidth}{@{\extracolsep{\fill}} c l r r r r r r @{}}
\toprule
Tier & Layout Model & Text-Edit$\downarrow$ & Formula-CDM$\uparrow$ & Table-TEDS$\uparrow$ & Table-TEDS-S$\uparrow$ & Read-Order$\downarrow$ & Overall$\uparrow$ \\
\midrule
\multirow{6}{*}{All}
 & DocLayout-YOLO & 0.133 & 85.69 & 84.36 & 87.77 & 0.180 & 85.57 \\
 & MinerU2.5 & 0.050 & 85.88 & 88.30 & 91.71 & 0.054 & 89.74 \\
 & Dolphin-v2 & 0.059 & 86.38 & 85.52 & 88.99 & 0.062 & 88.66 \\
 & PP-DocLayoutV2 & 0.039 & 89.81 & 90.22 & 93.52 & 0.048 & 92.04 \\
 & RT-DocLayout & 0.036 & 93.26 & 90.80 & 94.22 & 0.045 & 93.47 \\
 & \textbf{D\textsuperscript{2}RO} & \textbf{0.033} & \textbf{93.29} & \textbf{91.05} & \textbf{94.47} & \textbf{0.031} & \textbf{93.69} \\
\midrule
\multirow{6}{*}{Easy}
 & DocLayout-YOLO & 0.184 & 81.03 & 82.69 & 85.96 & 0.184 & 81.78 \\
 & MinerU2.5 & 0.054 & 84.25 & 88.53 & 91.66 & 0.040 & 89.11 \\
 & Dolphin-v2 & 0.066 & 85.43 & 86.70 & 89.88 & 0.051 & 88.51 \\
 & PP-DocLayoutV2 & 0.041 & 87.83 & 91.59 & 94.48 & 0.027 & 91.78 \\
 & RT-DocLayout & \textbf{0.034} & 92.14 & \textbf{92.13} & \textbf{95.02} & 0.022 & 93.61 \\
 & \textbf{D\textsuperscript{2}RO} & \textbf{0.034} & \textbf{92.88} & 91.42 & 94.40 & \textbf{0.017} & \textbf{93.65} \\
\midrule
\multirow{6}{*}{Middle}
 & DocLayout-YOLO & 0.104 & 87.30 & 86.44 & 90.42 & 0.140 & 87.78 \\
 & MinerU2.5 & 0.039 & 84.68 & 88.33 & 92.14 & 0.046 & 89.72 \\
 & Dolphin-v2 & 0.046 & 85.44 & 84.85 & 88.76 & 0.057 & 88.56 \\
 & PP-DocLayoutV2 & 0.030 & 90.75 & 87.92 & 91.58 & 0.047 & 91.89 \\
 & RT-DocLayout & 0.028 & \textbf{93.49} & 87.42 & 91.48 & 0.046 & 92.71 \\
 & \textbf{D\textsuperscript{2}RO} & \textbf{0.025} & 92.77 & \textbf{89.67} & \textbf{93.71} & \textbf{0.034} & \textbf{93.32} \\
\midrule
\multirow{6}{*}{Hard}
 & DocLayout-YOLO & 0.071 & 86.80 & 86.45 & 89.24 & 0.224 & 88.73 \\
 & MinerU2.5 & 0.055 & 87.70 & 87.33 & 91.00 & 0.091 & 89.84 \\
 & Dolphin-v2 & 0.063 & 87.66 & 82.34 & 86.05 & 0.093 & 87.91 \\
 & PP-DocLayoutV2 & 0.047 & 90.03 & 89.73 & 93.89 & 0.092 & 91.68 \\
 & RT-DocLayout & 0.052 & 93.66 & \textbf{92.68} & \textbf{96.79} & 0.091 & 93.71 \\
 & \textbf{D\textsuperscript{2}RO} & \textbf{0.041} & \textbf{93.95} & 92.48 & 96.33 & \textbf{0.054} & \textbf{94.10} \\
\bottomrule
\end{tabular*}}
\caption{Real5-OmniDocBench (Scanning): full metrics by difficulty.}
\label{tab:f-scan}
\end{table*}

\begin{table*}[tp]
\centering
{\footnotesize
\setlength{\tabcolsep}{3.0pt}
\begin{tabular*}{\textwidth}{@{\extracolsep{\fill}} c l r r r r r r @{}}
\toprule
Tier & Layout Model & Text-Edit$\downarrow$ & Formula-CDM$\uparrow$ & Table-TEDS$\uparrow$ & Table-TEDS-S$\uparrow$ & Read-Order$\downarrow$ & Overall$\uparrow$ \\
\midrule
\multirow{6}{*}{All}
 & DocLayout-YOLO & 0.209 & 79.96 & 73.98 & 77.29 & 0.261 & 77.67 \\
 & MinerU2.5 & 0.056 & 84.54 & 88.77 & 92.40 & 0.052 & 89.24 \\
 & Dolphin-v2 & 0.113 & 77.19 & 77.25 & 80.36 & 0.087 & 81.06 \\
 & PP-DocLayoutV2 & 0.102 & 85.49 & 74.55 & 77.63 & 0.107 & 83.28 \\
 & RT-DocLayout & 0.050 & 90.82 & \textbf{89.58} & \textbf{93.56} & 0.060 & 91.81 \\
 & \textbf{D\textsuperscript{2}RO} & \textbf{0.047} & \textbf{91.50} & 89.12 & 92.96 & \textbf{0.044} & \textbf{91.97} \\
\midrule
\multirow{6}{*}{Easy}
 & DocLayout-YOLO & 0.260 & 76.69 & 71.78 & 74.78 & 0.252 & 74.14 \\
 & MinerU2.5 & 0.052 & 82.60 & 89.49 & 92.48 & 0.031 & 88.98 \\
 & Dolphin-v2 & 0.083 & 81.40 & 81.21 & 84.04 & 0.048 & 84.77 \\
 & PP-DocLayoutV2 & 0.094 & 84.31 & 76.26 & 78.96 & 0.080 & 83.72 \\
 & RT-DocLayout & \textbf{0.041} & \textbf{91.48} & \textbf{90.80} & \textbf{93.87} & 0.035 & \textbf{92.73} \\
 & \textbf{D\textsuperscript{2}RO} & 0.043 & 90.74 & 90.28 & 93.48 & \textbf{0.030} & 92.23 \\
\midrule
\multirow{6}{*}{Middle}
 & DocLayout-YOLO & 0.165 & 83.41 & 75.47 & 79.25 & 0.233 & 80.78 \\
 & MinerU2.5 & 0.032 & 84.05 & \textbf{88.75} & \textbf{93.12} & \textbf{0.034} & 89.87 \\
 & Dolphin-v2 & 0.097 & 79.14 & 74.45 & 77.85 & 0.076 & 81.31 \\
 & PP-DocLayoutV2 & 0.108 & 87.54 & 66.83 & 70.37 & 0.123 & 81.20 \\
 & RT-DocLayout & 0.035 & 91.05 & 86.83 & 91.67 & 0.052 & 91.45 \\
 & \textbf{D\textsuperscript{2}RO} & \textbf{0.029} & \textbf{92.00} & 87.78 & 91.99 & 0.042 & \textbf{92.29} \\
\midrule
\multirow{6}{*}{Hard}
 & DocLayout-YOLO & 0.164 & 78.75 & 79.33 & 82.82 & 0.314 & 80.55 \\
 & MinerU2.5 & 0.097 & 85.95 & 86.09 & 90.65 & 0.120 & 87.45 \\
 & Dolphin-v2 & 0.193 & 73.35 & 67.85 & 71.48 & 0.181 & 73.97 \\
 & PP-DocLayoutV2 & 0.110 & 84.40 & 83.89 & 87.49 & 0.143 & 85.75 \\
 & RT-DocLayout & 0.086 & 90.28 & \textbf{90.56} & \textbf{96.28} & 0.119 & \textbf{90.73} \\
 & \textbf{D\textsuperscript{2}RO} & \textbf{0.078} & \textbf{91.47} & 87.42 & 92.97 & \textbf{0.075} & 90.37 \\
\bottomrule
\end{tabular*}}
\caption{Real5-OmniDocBench (Screen-Photography): full metrics by difficulty.}
\label{tab:f-screen}
\end{table*}

\begin{table*}[tp]
\centering
{\footnotesize
\setlength{\tabcolsep}{3.0pt}
\begin{tabular*}{\textwidth}{@{\extracolsep{\fill}} c l r r r r r r @{}}
\toprule
Tier & Layout Model & Text-Edit$\downarrow$ & Formula-CDM$\uparrow$ & Table-TEDS$\uparrow$ & Table-TEDS-S$\uparrow$ & Read-Order$\downarrow$ & Overall$\uparrow$ \\
\midrule
\multirow{6}{*}{All}
 & DocLayout-YOLO & 0.492 & 57.82 & 37.66 & 40.17 & 0.583 & 48.74 \\
 & MinerU2.5 & 0.227 & 78.51 & 72.71 & 81.07 & 0.131 & 76.16 \\
 & Dolphin-v2 & 0.339 & 65.26 & 18.15 & 20.44 & 0.175 & 49.84 \\
 & PP-DocLayoutV2 & 0.184 & 79.63 & 69.83 & 75.03 & 0.183 & 77.03 \\
 & RT-DocLayout & 0.049 & 90.84 & 88.52 & 92.39 & 0.062 & 91.50 \\
 & \textbf{D\textsuperscript{2}RO} & \textbf{0.039} & \textbf{91.04} & \textbf{89.63} & \textbf{93.42} & \textbf{0.037} & \textbf{92.24} \\
\midrule
\multirow{6}{*}{Easy}
 & DocLayout-YOLO & 0.566 & 53.00 & 35.20 & 37.63 & 0.553 & 43.87 \\
 & MinerU2.5 & 0.217 & 76.54 & 75.71 & 83.42 & 0.072 & 76.86 \\
 & Dolphin-v2 & 0.323 & 62.33 & 15.72 & 17.33 & 0.104 & 48.57 \\
 & PP-DocLayoutV2 & 0.194 & 78.35 & 76.21 & 81.01 & 0.148 & 78.38 \\
 & RT-DocLayout & 0.046 & 87.41 & \textbf{89.40} & \textbf{92.80} & 0.033 & 90.74 \\
 & \textbf{D\textsuperscript{2}RO} & \textbf{0.039} & \textbf{91.63} & 89.39 & 92.79 & \textbf{0.021} & \textbf{92.37} \\
\midrule
\multirow{6}{*}{Middle}
 & DocLayout-YOLO & 0.475 & 56.93 & 36.29 & 39.12 & 0.535 & 48.57 \\
 & MinerU2.5 & 0.252 & 80.36 & 66.91 & 77.09 & 0.142 & 74.02 \\
 & Dolphin-v2 & 0.324 & 66.85 & 12.69 & 15.70 & 0.173 & 49.05 \\
 & PP-DocLayoutV2 & 0.171 & 81.21 & 62.49 & 68.21 & 0.173 & 75.52 \\
 & RT-DocLayout & 0.044 & \textbf{91.74} & 86.30 & 90.44 & 0.063 & 91.21 \\
 & \textbf{D\textsuperscript{2}RO} & \textbf{0.034} & 89.28 & \textbf{88.89} & \textbf{92.99} & \textbf{0.041} & \textbf{91.60} \\
\midrule
\multirow{6}{*}{Hard}
 & DocLayout-YOLO & 0.367 & 61.03 & 49.88 & 52.02 & 0.709 & 58.06 \\
 & MinerU2.5 & 0.217 & 77.90 & 73.22 & 80.22 & 0.235 & 76.49 \\
 & Dolphin-v2 & 0.391 & 65.47 & 38.73 & 42.08 & 0.323 & 55.04 \\
 & PP-DocLayoutV2 & 0.179 & 78.96 & 60.55 & 66.20 & 0.265 & 73.86 \\
 & RT-DocLayout & 0.060 & 91.87 & 89.76 & 94.86 & 0.120 & 91.89 \\
 & \textbf{D\textsuperscript{2}RO} & \textbf{0.047} & \textbf{92.24} & \textbf{92.04} & \textbf{96.71} & \textbf{0.063} & \textbf{93.18} \\
\bottomrule
\end{tabular*}}
\caption{Real5-OmniDocBench (Skew): full metrics by difficulty.}
\label{tab:f-skew}
\end{table*}

\begin{table*}[tp]
\centering
{\footnotesize
\setlength{\tabcolsep}{3.0pt}
\begin{tabular*}{\textwidth}{@{\extracolsep{\fill}} c l r r r r r r @{}}
\toprule
Tier & Layout Model & Text-Edit$\downarrow$ & Formula-CDM$\uparrow$ & Table-TEDS$\uparrow$ & Table-TEDS-S$\uparrow$ & Read-Order$\downarrow$ & Overall$\uparrow$ \\
\midrule
\multirow{6}{*}{All}
 & DocLayout-YOLO & 0.269 & 80.47 & 70.49 & 74.06 & 0.349 & 74.70 \\
 & MinerU2.5 & 0.119 & 81.90 & 81.80 & 87.21 & 0.093 & 83.92 \\
 & Dolphin-v2 & 0.331 & 61.16 & 29.71 & 32.71 & 0.196 & 52.58 \\
 & PP-DocLayoutV2 & 0.095 & 86.89 & 80.56 & 85.29 & 0.097 & 86.00 \\
 & RT-DocLayout & \textbf{0.054} & \textbf{91.57} & 87.26 & 91.87 & 0.063 & 91.14 \\
 & \textbf{D\textsuperscript{2}RO} & \textbf{0.054} & 91.54 & \textbf{89.08} & \textbf{93.41} & \textbf{0.043} & \textbf{91.75} \\
\midrule
\multirow{6}{*}{Easy}
 & DocLayout-YOLO & 0.328 & 72.90 & 69.92 & 73.23 & 0.299 & 70.02 \\
 & MinerU2.5 & 0.102 & 75.80 & 85.16 & 89.86 & 0.052 & 83.59 \\
 & Dolphin-v2 & 0.296 & 55.20 & 26.81 & 28.83 & 0.105 & 50.81 \\
 & PP-DocLayoutV2 & 0.089 & 84.33 & 85.70 & 89.91 & 0.058 & 87.03 \\
 & RT-DocLayout & 0.053 & \textbf{90.14} & 88.02 & 92.28 & 0.032 & 90.97 \\
 & \textbf{D\textsuperscript{2}RO} & \textbf{0.052} & 89.57 & \textbf{90.12} & \textbf{94.18} & \textbf{0.028} & \textbf{91.48} \\
\midrule
\multirow{6}{*}{Middle}
 & DocLayout-YOLO & 0.216 & 85.05 & 71.06 & 75.42 & 0.308 & 78.16 \\
 & MinerU2.5 & 0.116 & 82.84 & 76.86 & 83.46 & 0.090 & 82.71 \\
 & Dolphin-v2 & 0.341 & 60.34 & 30.35 & 34.51 & 0.214 & 52.19 \\
 & PP-DocLayoutV2 & 0.096 & 87.69 & 76.55 & 82.21 & 0.106 & 84.90 \\
 & RT-DocLayout & \textbf{0.045} & 91.17 & 86.26 & \textbf{91.43} & 0.062 & 90.98 \\
 & \textbf{D\textsuperscript{2}RO} & 0.046 & \textbf{92.40} & \textbf{86.81} & 91.34 & \textbf{0.044} & \textbf{91.52} \\
\midrule
\multirow{6}{*}{Hard}
 & DocLayout-YOLO & 0.220 & 80.59 & 71.49 & 74.41 & 0.503 & 76.71 \\
 & MinerU2.5 & 0.159 & 84.24 & 79.13 & 84.80 & 0.180 & 82.48 \\
 & Dolphin-v2 & 0.390 & 64.91 & 39.48 & 43.86 & 0.357 & 55.14 \\
 & PP-DocLayoutV2 & 0.104 & 87.55 & 69.17 & 74.02 & 0.164 & 82.10 \\
 & RT-DocLayout & 0.069 & \textbf{92.66} & 86.37 & 91.22 & 0.127 & 90.71 \\
 & \textbf{D\textsuperscript{2}RO} & \textbf{0.065} & 91.84 & \textbf{89.80} & \textbf{94.76} & \textbf{0.075} & \textbf{91.70} \\
\bottomrule
\end{tabular*}}
\caption{Real5-OmniDocBench (Warping): full metrics by difficulty.}
\label{tab:f-warp}
\end{table*}

\begin{table*}[tp]
\centering
{\footnotesize
\setlength{\tabcolsep}{3.0pt}
\begin{tabular*}{\textwidth}{@{\extracolsep{\fill}} l l r r r r r r @{}}
\toprule
Layout Model & Recognition Backend & Text-Edit$\downarrow$ & Formula-CDM$\uparrow$ & Table-TEDS$\uparrow$ & Table-TEDS-S$\uparrow$ & Read-Order$\downarrow$ & Overall$\uparrow$ \\
\midrule
DocLayout-YOLO & Dolphin-v2 & 0.150 & 83.92 & 83.47 & 86.58 & 0.178 & 84.14 \\
DocLayout-YOLO & MinerU2.5 & 0.138 & 87.26 & 83.73 & 87.43 & 0.177 & 85.73 \\
DocLayout-YOLO & MonkeyOCR-pro-3B & 0.130 & 85.99 & 82.31 & 85.78 & 0.169 & 85.10 \\
DocLayout-YOLO & PaddleOCR-VL-1.5 & 0.127 & 88.74 & 85.83 & 88.59 & 0.169 & 87.29 \\
\midrule
MinerU2.5 & Dolphin-v2 & 0.068 & 83.55 & 88.02 & 91.24 & 0.062 & 88.25 \\
MinerU2.5 & MinerU2.5 & 0.052 & 87.81 & 87.95 & 92.06 & 0.053 & 90.17 \\
MinerU2.5 & MonkeyOCR-pro-3B & 0.047 & 87.06 & 86.71 & 90.84 & 0.050 & 89.69 \\
MinerU2.5 & PaddleOCR-VL-1.5 & 0.046 & 87.57 & 90.92 & 93.87 & 0.051 & 91.31 \\
\midrule
Dolphin-v2 & Dolphin-v2 & 0.073 & 83.04 & 86.69 & 90.38 & 0.067 & 87.49 \\
Dolphin-v2 & MinerU2.5 & 0.055 & 87.71 & 86.57 & 90.67 & 0.067 & 89.58 \\
Dolphin-v2 & MonkeyOCR-pro-3B & 0.051 & 87.28 & 85.24 & 89.17 & 0.061 & 89.14 \\
Dolphin-v2 & PaddleOCR-VL-1.5 & 0.049 & 87.60 & 88.36 & 91.45 & 0.060 & 90.36 \\
\midrule
PP-DocLayoutV2 & Dolphin-v2 & 0.073 & 83.04 & 86.69 & 90.38 & 0.067 & 87.49 \\
PP-DocLayoutV2 & MinerU2.5 & 0.042 & 90.51 & 89.66 & 93.63 & 0.051 & 92.00 \\
PP-DocLayoutV2 & MonkeyOCR-pro-3B & 0.038 & 89.41 & 88.41 & 92.43 & 0.045 & 91.32 \\
PP-DocLayoutV2 & PaddleOCR-VL-1.5 & 0.034 & 92.09 & 92.03 & 94.94 & 0.042 & 93.56 \\
\midrule
RT-DocLayout & Dolphin-v2 & 0.060 & \textbf{89.17} & 89.00 & 92.54 & 0.058 & 90.72 \\
RT-DocLayout & MinerU2.5 & 0.043 & \textbf{92.19} & \textbf{90.12} & \textbf{94.39} & 0.049 & \textbf{92.68} \\
RT-DocLayout & MonkeyOCR-pro-3B & 0.039 & \textbf{92.37} & 89.07 & 92.82 & 0.044 & 92.51 \\
RT-DocLayout & PaddleOCR-VL-1.5 & 0.035 & \textbf{94.16} & \textbf{92.68} & \textbf{95.72} & 0.042 & 94.46 \\
\midrule
\textbf{D\textsuperscript{2}RO} & Dolphin-v2 & \textbf{0.055} & 88.66 & \textbf{90.19} & \textbf{93.54} & \textbf{0.043} & \textbf{91.11} \\
\textbf{D\textsuperscript{2}RO} & MinerU2.5 & \textbf{0.039} & 91.88 & 89.72 & 93.70 & \textbf{0.035} & 92.57 \\
\textbf{D\textsuperscript{2}RO} & MonkeyOCR-pro-3B & \textbf{0.036} & 92.04 & \textbf{89.19} & \textbf{93.17} & \textbf{0.031} & \textbf{92.55} \\
\textbf{D\textsuperscript{2}RO} & PaddleOCR-VL-1.5 & \textbf{0.030} & 93.94 & \textbf{92.68} & 95.62 & \textbf{0.029} & \textbf{94.55} \\
\bottomrule
\end{tabular*}}
\caption{OmniDocBench v1.5 (Raw): full metrics by recognition backend.}
\label{tab:f-raw-backend}
\end{table*}

\begin{table*}[tp]
\centering
{\footnotesize
\setlength{\tabcolsep}{3.0pt}
\begin{tabular*}{\textwidth}{@{\extracolsep{\fill}} l l r r r r r r @{}}
\toprule
Layout Model & Recognition Backend & Text-Edit$\downarrow$ & Formula-CDM$\uparrow$ & Table-TEDS$\uparrow$ & Table-TEDS-S$\uparrow$ & Read-Order$\downarrow$ & Overall$\uparrow$ \\
\midrule
DocLayout-YOLO & Dolphin-v2 & 0.184 & 80.52 & 80.84 & 84.59 & 0.241 & 81.00 \\
DocLayout-YOLO & MinerU2.5 & 0.176 & 84.74 & 80.95 & 85.37 & 0.237 & 82.68 \\
DocLayout-YOLO & MonkeyOCR-pro-3B & 0.167 & 82.92 & 79.73 & 84.05 & 0.230 & 81.99 \\
DocLayout-YOLO & PaddleOCR-VL-1.5 & 0.163 & 84.24 & 83.00 & 86.77 & 0.228 & 83.65 \\
\midrule
MinerU2.5 & Dolphin-v2 & 0.086 & 81.39 & 85.75 & 90.04 & 0.077 & 86.17 \\
MinerU2.5 & MinerU2.5 & 0.076 & 86.34 & 85.33 & 90.33 & 0.072 & 88.02 \\
MinerU2.5 & MonkeyOCR-pro-3B & 0.064 & 84.10 & 85.17 & 89.85 & 0.065 & 87.63 \\
MinerU2.5 & PaddleOCR-VL-1.5 & 0.059 & 86.06 & 87.74 & 91.75 & 0.058 & 89.29 \\
\midrule
Dolphin-v2 & Dolphin-v2 & 0.269 & 52.72 & 66.26 & 71.40 & 0.192 & 64.03 \\
Dolphin-v2 & MinerU2.5 & 0.312 & 58.45 & 48.36 & 51.16 & 0.252 & 58.54 \\
Dolphin-v2 & MonkeyOCR-pro-3B & 0.200 & 77.62 & 47.28 & 50.21 & 0.128 & 68.31 \\
Dolphin-v2 & PaddleOCR-VL-1.5 & 0.201 & 69.40 & 49.09 & 51.82 & 0.123 & 66.15 \\
\midrule
PP-DocLayoutV2 & Dolphin-v2 & 0.075 & 85.73 & 85.65 & 89.75 & 0.073 & 87.97 \\
PP-DocLayoutV2 & MinerU2.5 & 0.064 & 88.23 & 85.35 & 90.19 & 0.069 & 89.06 \\
PP-DocLayoutV2 & MonkeyOCR-pro-3B & 0.053 & 86.77 & 85.08 & 89.66 & 0.060 & 88.86 \\
PP-DocLayoutV2 & PaddleOCR-VL-1.5 & 0.048 & 89.83 & 87.33 & 91.18 & 0.056 & 90.80 \\
\midrule
RT-DocLayout & Dolphin-v2 & 0.073 & \textbf{87.50} & \textbf{88.00} & \textbf{92.08} & 0.070 & \textbf{89.39} \\
RT-DocLayout & MinerU2.5 & 0.062 & \textbf{90.80} & 86.31 & 91.45 & 0.066 & 90.31 \\
RT-DocLayout & MonkeyOCR-pro-3B & 0.055 & \textbf{88.76} & 85.86 & \textbf{90.43} & 0.058 & 89.72 \\
RT-DocLayout & PaddleOCR-VL-1.5 & 0.045 & \textbf{91.90} & \textbf{89.32} & \textbf{93.71} & 0.052 & 92.22 \\
\midrule
\textbf{D\textsuperscript{2}RO} & Dolphin-v2 & \textbf{0.069} & 86.57 & 87.54 & 91.50 & \textbf{0.056} & 89.06 \\
\textbf{D\textsuperscript{2}RO} & MinerU2.5 & \textbf{0.055} & 90.13 & \textbf{86.91} & \textbf{92.04} & \textbf{0.052} & \textbf{90.50} \\
\textbf{D\textsuperscript{2}RO} & MonkeyOCR-pro-3B & \textbf{0.050} & 88.55 & \textbf{85.90} & 90.42 & \textbf{0.043} & \textbf{89.82} \\
\textbf{D\textsuperscript{2}RO} & PaddleOCR-VL-1.5 & \textbf{0.043} & 91.71 & 89.27 & 93.24 & \textbf{0.039} & \textbf{92.24} \\
\bottomrule
\end{tabular*}}
\caption{Real5-OmniDocBench (Illumination): full metrics by recognition backend.}
\label{tab:f-illum-backend}
\end{table*}

\begin{table*}[tp]
\centering
{\footnotesize
\setlength{\tabcolsep}{3.0pt}
\begin{tabular*}{\textwidth}{@{\extracolsep{\fill}} l l r r r r r r @{}}
\toprule
Layout Model & Recognition Backend & Text-Edit$\downarrow$ & Formula-CDM$\uparrow$ & Table-TEDS$\uparrow$ & Table-TEDS-S$\uparrow$ & Read-Order$\downarrow$ & Overall$\uparrow$ \\
\midrule
DocLayout-YOLO & Dolphin-v2 & 0.156 & 82.56 & 83.19 & 86.48 & 0.186 & 83.40 \\
DocLayout-YOLO & MinerU2.5 & 0.142 & 85.13 & 84.11 & 88.32 & 0.182 & 85.00 \\
DocLayout-YOLO & MonkeyOCR-pro-3B & 0.137 & 84.09 & 81.89 & 86.32 & 0.179 & 84.09 \\
DocLayout-YOLO & PaddleOCR-VL-1.5 & 0.133 & 85.69 & 84.36 & 87.77 & 0.180 & 85.57 \\
\midrule
MinerU2.5 & Dolphin-v2 & 0.076 & 82.23 & 86.95 & 90.65 & 0.066 & 87.20 \\
MinerU2.5 & MinerU2.5 & 0.065 & 85.59 & 86.06 & 90.14 & 0.066 & 88.37 \\
MinerU2.5 & MonkeyOCR-pro-3B & 0.053 & 86.35 & 85.10 & 89.37 & 0.056 & 88.70 \\
MinerU2.5 & PaddleOCR-VL-1.5 & 0.050 & 85.88 & 88.30 & 91.71 & 0.054 & 89.74 \\
\midrule
Dolphin-v2 & Dolphin-v2 & 0.085 & 81.84 & 83.85 & 87.56 & 0.076 & 85.72 \\
Dolphin-v2 & MinerU2.5 & 0.071 & 85.16 & 85.05 & 89.31 & 0.074 & 87.70 \\
Dolphin-v2 & MonkeyOCR-pro-3B & 0.062 & 86.18 & 83.58 & 87.83 & 0.063 & 87.86 \\
Dolphin-v2 & PaddleOCR-VL-1.5 & 0.059 & 86.38 & 85.52 & 88.99 & 0.062 & 88.66 \\
\midrule
PP-DocLayoutV2 & Dolphin-v2 & 0.068 & 86.82 & 88.35 & 91.94 & 0.062 & 89.46 \\
PP-DocLayoutV2 & MinerU2.5 & 0.049 & 89.32 & 88.54 & 92.72 & 0.055 & 90.98 \\
PP-DocLayoutV2 & MonkeyOCR-pro-3B & 0.045 & 89.07 & 86.87 & 91.12 & 0.052 & 90.47 \\
PP-DocLayoutV2 & PaddleOCR-VL-1.5 & 0.039 & 89.81 & 90.22 & 93.52 & 0.048 & 92.04 \\
\midrule
RT-DocLayout & Dolphin-v2 & 0.064 & 88.06 & \textbf{89.39} & \textbf{93.14} & 0.059 & 90.36 \\
RT-DocLayout & MinerU2.5 & 0.045 & \textbf{90.35} & 89.35 & \textbf{93.54} & 0.049 & 91.74 \\
RT-DocLayout & MonkeyOCR-pro-3B & 0.042 & \textbf{91.04} & \textbf{88.38} & \textbf{92.56} & 0.046 & \textbf{91.73} \\
RT-DocLayout & PaddleOCR-VL-1.5 & 0.036 & 93.26 & 90.80 & 94.22 & 0.046 & 93.47 \\
\midrule
\textbf{D\textsuperscript{2}RO} & Dolphin-v2 & \textbf{0.061} & \textbf{88.22} & 89.09 & 92.79 & \textbf{0.045} & \textbf{90.40} \\
\textbf{D\textsuperscript{2}RO} & MinerU2.5 & \textbf{0.042} & 90.21 & \textbf{89.37} & \textbf{93.54} & \textbf{0.038} & \textbf{91.78} \\
\textbf{D\textsuperscript{2}RO} & MonkeyOCR-pro-3B & \textbf{0.038} & 89.88 & 87.63 & 91.83 & \textbf{0.033} & 91.23 \\
\textbf{D\textsuperscript{2}RO} & PaddleOCR-VL-1.5 & \textbf{0.033} & \textbf{93.29} & \textbf{91.05} & \textbf{94.47} & \textbf{0.031} & \textbf{93.69} \\
\bottomrule
\end{tabular*}}
\caption{Real5-OmniDocBench (Scanning): full metrics by recognition backend.}
\label{tab:f-scan-backend}
\end{table*}

\begin{table*}[tp]
\centering
{\footnotesize
\setlength{\tabcolsep}{3.0pt}
\begin{tabular*}{\textwidth}{@{\extracolsep{\fill}} l l r r r r r r @{}}
\toprule
Layout Model & Recognition Backend & Text-Edit$\downarrow$ & Formula-CDM$\uparrow$ & Table-TEDS$\uparrow$ & Table-TEDS-S$\uparrow$ & Read-Order$\downarrow$ & Overall$\uparrow$ \\
\midrule
DocLayout-YOLO & Dolphin-v2 & 0.229 & 77.15 & 73.49 & 77.15 & 0.268 & 75.90 \\
DocLayout-YOLO & MinerU2.5 & 0.232 & 80.76 & 74.57 & 78.29 & 0.272 & 77.38 \\
DocLayout-YOLO & MonkeyOCR-pro-3B & 0.219 & 79.39 & 73.17 & 77.04 & 0.264 & 76.89 \\
DocLayout-YOLO & PaddleOCR-VL-1.5 & 0.209 & 79.96 & 73.98 & 77.29 & 0.261 & 77.67 \\
\midrule
MinerU2.5 & Dolphin-v2 & 0.086 & 80.47 & 85.78 & 89.65 & 0.071 & 85.89 \\
MinerU2.5 & MinerU2.5 & 0.073 & 86.24 & 85.89 & 90.47 & 0.066 & 88.29 \\
MinerU2.5 & MonkeyOCR-pro-3B & 0.069 & 83.64 & 84.72 & 89.59 & 0.061 & 87.16 \\
MinerU2.5 & PaddleOCR-VL-1.5 & 0.056 & 84.54 & 88.77 & 92.40 & 0.052 & 89.24 \\
\midrule
Dolphin-v2 & Dolphin-v2 & 0.175 & 60.00 & 77.45 & 81.70 & 0.138 & 73.30 \\
Dolphin-v2 & MinerU2.5 & 0.149 & 69.48 & 75.72 & 79.73 & 0.130 & 76.75 \\
Dolphin-v2 & MonkeyOCR-pro-3B & 0.118 & 81.10 & 73.75 & 78.25 & 0.091 & 81.01 \\
Dolphin-v2 & PaddleOCR-VL-1.5 & 0.113 & 77.19 & 77.25 & 80.36 & 0.087 & 81.06 \\
\midrule
PP-DocLayoutV2 & Dolphin-v2 & 0.130 & 82.56 & 73.75 & 77.39 & 0.126 & 81.11 \\
PP-DocLayoutV2 & MinerU2.5 & 0.120 & 84.24 & 73.69 & 77.96 & 0.122 & 81.98 \\
PP-DocLayoutV2 & MonkeyOCR-pro-3B & 0.113 & 83.58 & 72.53 & 76.58 & 0.113 & 81.60 \\
PP-DocLayoutV2 & PaddleOCR-VL-1.5 & 0.102 & 85.49 & 74.55 & 77.63 & 0.107 & 83.28 \\
\midrule
RT-DocLayout & Dolphin-v2 & 0.082 & \textbf{86.30} & \textbf{87.71} & \textbf{91.79} & 0.079 & \textbf{88.61} \\
RT-DocLayout & MinerU2.5 & 0.066 & \textbf{90.01} & \textbf{87.77} & \textbf{92.70} & 0.070 & \textbf{90.38} \\
RT-DocLayout & MonkeyOCR-pro-3B & 0.065 & \textbf{88.48} & \textbf{87.07} & \textbf{91.80} & 0.063 & \textbf{89.67} \\
RT-DocLayout & PaddleOCR-VL-1.5 & 0.050 & 90.82 & \textbf{89.58} & \textbf{93.56} & 0.059 & 91.81 \\
\midrule
\textbf{D\textsuperscript{2}RO} & Dolphin-v2 & \textbf{0.081} & 85.68 & 87.38 & 91.31 & \textbf{0.067} & 88.33 \\
\textbf{D\textsuperscript{2}RO} & MinerU2.5 & \textbf{0.063} & 89.91 & 87.36 & 92.09 & \textbf{0.058} & 90.31 \\
\textbf{D\textsuperscript{2}RO} & MonkeyOCR-pro-3B & \textbf{0.062} & 87.92 & 86.57 & 91.36 & \textbf{0.051} & 89.44 \\
\textbf{D\textsuperscript{2}RO} & PaddleOCR-VL-1.5 & \textbf{0.047} & \textbf{91.50} & 89.12 & 92.96 & \textbf{0.044} & \textbf{91.97} \\
\bottomrule
\end{tabular*}}
\caption{Real5-OmniDocBench (Screen-Photography): full metrics by recognition backend.}
\label{tab:f-screen-backend}
\end{table*}

\begin{table*}[tp]
\centering
{\footnotesize
\setlength{\tabcolsep}{3.0pt}
\begin{tabular*}{\textwidth}{@{\extracolsep{\fill}} l l r r r r r r @{}}
\toprule
Layout Model & Recognition Backend & Text-Edit$\downarrow$ & Formula-CDM$\uparrow$ & Table-TEDS$\uparrow$ & Table-TEDS-S$\uparrow$ & Read-Order$\downarrow$ & Overall$\uparrow$ \\
\midrule
DocLayout-YOLO & Dolphin-v2 & 0.492 & 59.62 & 38.72 & 41.05 & 0.587 & 49.71 \\
DocLayout-YOLO & MinerU2.5 & 0.542 & 56.17 & 37.94 & 40.41 & 0.603 & 46.62 \\
DocLayout-YOLO & MonkeyOCR-pro-3B & 0.475 & 61.30 & 36.37 & 38.97 & 0.579 & 50.06 \\
DocLayout-YOLO & PaddleOCR-VL-1.5 & 0.492 & 57.82 & 37.66 & 40.17 & 0.583 & 48.74 \\
\midrule
MinerU2.5 & Dolphin-v2 & 0.291 & 74.15 & 66.25 & 72.42 & 0.225 & 70.45 \\
MinerU2.5 & MinerU2.5 & 0.289 & 80.36 & 74.11 & 81.55 & 0.171 & 75.20 \\
MinerU2.5 & MonkeyOCR-pro-3B & 0.184 & 81.69 & 72.41 & 79.35 & 0.123 & 78.56 \\
MinerU2.5 & PaddleOCR-VL-1.5 & 0.227 & 78.51 & 72.71 & 81.07 & 0.131 & 76.16 \\
\midrule
Dolphin-v2 & Dolphin-v2 & 0.395 & 53.49 & 53.51 & 59.19 & 0.250 & 55.84 \\
Dolphin-v2 & MinerU2.5 & 0.552 & 43.13 & 20.06 & 21.57 & 0.405 & 36.01 \\
Dolphin-v2 & MonkeyOCR-pro-3B & 0.333 & 72.56 & 20.09 & 21.56 & 0.184 & 53.12 \\
Dolphin-v2 & PaddleOCR-VL-1.5 & 0.339 & 65.26 & 18.15 & 20.44 & 0.175 & 49.84 \\
\midrule
PP-DocLayoutV2 & Dolphin-v2 & 0.195 & 82.25 & 70.33 & 76.11 & 0.188 & 77.71 \\
PP-DocLayoutV2 & MinerU2.5 & 0.276 & 77.43 & 70.46 & 76.09 & 0.230 & 73.44 \\
PP-DocLayoutV2 & MonkeyOCR-pro-3B & 0.171 & 82.92 & 70.11 & 74.90 & 0.177 & 78.65 \\
PP-DocLayoutV2 & PaddleOCR-VL-1.5 & 0.184 & 79.63 & 69.83 & 75.03 & 0.183 & 77.03 \\
\midrule
RT-DocLayout & Dolphin-v2 & 0.076 & 87.18 & 84.50 & 89.21 & 0.078 & 88.04 \\
RT-DocLayout & MinerU2.5 & 0.083 & \textbf{89.26} & 83.18 & 88.56 & 0.070 & 88.06 \\
RT-DocLayout & MonkeyOCR-pro-3B & 0.060 & \textbf{89.83} & 81.50 & 86.53 & 0.066 & 88.44 \\
RT-DocLayout & PaddleOCR-VL-1.5 & 0.049 & 90.84 & 88.52 & 92.39 & 0.062 & 91.50 \\
\midrule
\textbf{D\textsuperscript{2}RO} & Dolphin-v2 & \textbf{0.063} & \textbf{87.43} & \textbf{84.83} & \textbf{89.69} & \textbf{0.051} & \textbf{88.65} \\
\textbf{D\textsuperscript{2}RO} & MinerU2.5 & \textbf{0.067} & 89.15 & \textbf{84.08} & \textbf{89.55} & \textbf{0.047} & \textbf{88.86} \\
\textbf{D\textsuperscript{2}RO} & MonkeyOCR-pro-3B & \textbf{0.050} & 89.28 & \textbf{82.07} & \textbf{87.36} & \textbf{0.041} & \textbf{88.79} \\
\textbf{D\textsuperscript{2}RO} & PaddleOCR-VL-1.5 & \textbf{0.039} & \textbf{91.04} & \textbf{89.63} & \textbf{93.42} & \textbf{0.037} & \textbf{92.24} \\
\bottomrule
\end{tabular*}}
\caption{Real5-OmniDocBench (Skew): full metrics by recognition backend.}
\label{tab:f-skew-backend}
\end{table*}

\begin{table*}[tp]
\centering
{\footnotesize
\setlength{\tabcolsep}{3.0pt}
\begin{tabular*}{\textwidth}{@{\extracolsep{\fill}} l l r r r r r r @{}}
\toprule
Layout Model & Recognition Backend & Text-Edit$\downarrow$ & Formula-CDM$\uparrow$ & Table-TEDS$\uparrow$ & Table-TEDS-S$\uparrow$ & Read-Order$\downarrow$ & Overall$\uparrow$ \\
\midrule
DocLayout-YOLO & Dolphin-v2 & 0.271 & 77.73 & 70.17 & 73.46 & 0.358 & 73.59 \\
DocLayout-YOLO & MinerU2.5 & 0.301 & 79.70 & 69.20 & 73.11 & 0.364 & 72.92 \\
DocLayout-YOLO & MonkeyOCR-pro-3B & 0.255 & 81.30 & 68.59 & 72.33 & 0.342 & 74.81 \\
DocLayout-YOLO & PaddleOCR-VL-1.5 & 0.269 & 80.47 & 70.49 & 74.06 & 0.349 & 74.70 \\
\midrule
MinerU2.5 & Dolphin-v2 & 0.122 & 79.36 & 81.02 & 85.84 & 0.097 & 82.72 \\
MinerU2.5 & MinerU2.5 & 0.153 & 84.45 & 79.44 & 85.04 & 0.115 & 82.85 \\
MinerU2.5 & MonkeyOCR-pro-3B & 0.102 & 83.65 & 78.88 & 84.18 & 0.089 & 84.10 \\
MinerU2.5 & PaddleOCR-VL-1.5 & 0.119 & 81.90 & 81.80 & 87.21 & 0.093 & 83.92 \\
\midrule
Dolphin-v2 & Dolphin-v2 & 0.359 & 54.06 & 56.09 & 62.13 & 0.246 & 58.08 \\
Dolphin-v2 & MinerU2.5 & 0.461 & 51.29 & 30.96 & 33.17 & 0.356 & 45.38 \\
Dolphin-v2 & MonkeyOCR-pro-3B & 0.305 & 75.45 & 30.23 & 32.60 & 0.184 & 58.41 \\
Dolphin-v2 & PaddleOCR-VL-1.5 & 0.331 & 61.16 & 29.71 & 32.71 & 0.196 & 52.58 \\
\midrule
PP-DocLayoutV2 & Dolphin-v2 & 0.105 & 85.41 & 78.67 & 82.88 & 0.101 & 84.54 \\
PP-DocLayoutV2 & MinerU2.5 & 0.134 & 86.17 & 78.83 & 83.94 & 0.116 & 83.88 \\
PP-DocLayoutV2 & MonkeyOCR-pro-3B & 0.083 & 87.70 & 78.34 & 82.93 & 0.091 & 85.90 \\
PP-DocLayoutV2 & PaddleOCR-VL-1.5 & 0.095 & 86.89 & 80.56 & 85.29 & 0.097 & 86.00 \\
\midrule
RT-DocLayout & Dolphin-v2 & \textbf{0.076} & 87.10 & \textbf{85.90} & \textbf{90.58} & 0.078 & 88.47 \\
RT-DocLayout & MinerU2.5 & \textbf{0.078} & 90.68 & 84.05 & 89.70 & 0.075 & 88.96 \\
RT-DocLayout & MonkeyOCR-pro-3B & \textbf{0.058} & \textbf{89.77} & 84.20 & \textbf{89.09} & 0.069 & \textbf{89.38} \\
RT-DocLayout & PaddleOCR-VL-1.5 & \textbf{0.054} & \textbf{91.57} & 87.26 & 91.87 & 0.063 & 91.14 \\
\midrule
\textbf{D\textsuperscript{2}RO} & Dolphin-v2 & \textbf{0.076} & \textbf{88.06} & 85.35 & 89.87 & \textbf{0.053} & \textbf{88.61} \\
\textbf{D\textsuperscript{2}RO} & MinerU2.5 & 0.079 & \textbf{91.34} & \textbf{85.28} & \textbf{90.49} & \textbf{0.058} & \textbf{89.56} \\
\textbf{D\textsuperscript{2}RO} & MonkeyOCR-pro-3B & \textbf{0.058} & 88.78 & \textbf{84.26} & 89.07 & \textbf{0.046} & 89.07 \\
\textbf{D\textsuperscript{2}RO} & PaddleOCR-VL-1.5 & \textbf{0.054} & 91.54 & \textbf{89.08} & \textbf{93.41} & \textbf{0.043} & \textbf{91.75} \\
\bottomrule
\end{tabular*}}
\caption{Real5-OmniDocBench (Warping): full metrics by recognition backend.}
\label{tab:f-warp-backend}
\end{table*}

\end{document}